\documentclass{article}

\usepackage{microtype}
\usepackage{graphicx}
\usepackage{booktabs}
\usepackage{placeins}
\usepackage{algorithm}
\usepackage{algorithmic}
\usepackage[table]{xcolor}
\usepackage[hyperfootnotes=false]{hyperref}
\usepackage[preprint]{icml2027}
\renewcommand{\today}{December 25, 2026}
\usepackage{amsmath}
\usepackage{amssymb}

\hypersetup{
  pdftitle={U-Loop: Rethinking Recurrent Computation in Looped Transformers},
  pdfauthor={Yanzuo Jiang, Tonghan Wang},
  pdfsubject={Preprint},
  pdfkeywords={Training-free recurrence, looped Transformer, efficient inference}
}

\definecolor{taperblue}{RGB}{235,241,248}


\icmltitlerunning{U-Loop: Rethinking Recurrent Computation in Looped Transformers}

\begin{document}

\twocolumn[
\icmltitle{U-Loop: Rethinking Recurrent Computation in Looped Transformers}
\icmlsetsymbol{intern}{*}
\icmlsetsymbol{corresponding}{\textdagger}
\begin{icmlauthorlist}
  \icmlauthor{Yanzuo Jiang}{intern,tsinghua}
  \icmlauthor{Tonghan Wang}{corresponding,tsinghua}
\end{icmlauthorlist}
\icmlaffiliation{tsinghua}{College of AI, Tsinghua University, Beijing, China}
\icmlcorrespondingauthor{Tonghan Wang}{thw@mail.tsinghua.edu.cn}
\icmlkeywords{Training-free recurrence, looped Transformer, efficient inference}
\vskip 0.3in
]

\printAffiliationsAndNotice{\textsuperscript{*}Work done during an internship at Tsinghua University.\space}

\begin{abstract}

Looped Transformers increase effective depth by repeatedly executing shared layers. Existing training-free methods typically allocate the same amount of computation to each recurrent iteration. We therefore introduce \textbf{U-Loop}, a training-free architecture that allows recurrent spans to contract and expand across iterations while retaining a common terminal layer. To identify effective schedules without expensive downstream evaluations, we propose \textbf{Entropy-Aware Recurrent Scheduling (EARS)}, an offline scheduling method that ranks candidate schedules by calibrated probability gains on teacher-generated reference tokens at high-entropy positions. Across four frozen models and nine benchmarks, U-Loop achieves the highest average accuracy on each model among the evaluated methods. Relative to the frozen backbone, U-Loop improves \mbox{HotpotQA} by $+6.64$~pp on Qwen3-1.7B, MMLU by $+2.19$~pp on Qwen3-0.6B, and MATH-500 and BBH by $+4.60$~pp and $+3.52$~pp on Llama-3.2-3B, respectively. We further extend to four iterations with a fixed budget of nine additional layer calls on Qwen3-1.7B and find that EARS identifies the best of ten feasible schedules, improving mean accuracy over uniform recurrence by $+2.24$~pp across four generation benchmarks.

\end{abstract}

\section{Introduction}
\label{sec:intro}

Looped Transformers increase effective depth
through repeated applications of shared layers
without introducing additional parameters
\citep{dehghani2019universal,saunshi2025reasoning}.
Recurrence can operate at different granularities.
\emph{Model-level looping} repeats the entire
Transformer stack \citep{zhu2025ouro},
\emph{block-level looping} repeats a contiguous
group of layers as a unit
\citep{geiping2025scaling,ekbote2026loop},
and \emph{layer-level looping} repeats each
selected layer before advancing to the next
\citep{gao2026loopies,chen2026uploop}.
Recent work repeats middle blocks in frozen
models to improve reasoning \citep{lys2026inner},
including Training-Free Looped Transformers (TFLT)
\citep{chen2026tflt}.
Others adapt step sizes via the Trajectory Adaptive
Progress--Fluctuation Scheduler (TAPS)
\citep{wang2026taps}, vary the number of
recurrent iterations
\citep{bae2025recursions,ladhak2026one,
wang2026recurtrace}, gate recurrence based on
token entropy \citep{bhattacharjee2026eglr},
or search over recurrent structures
\citep{chen2026programs}.
However, most block-level approaches keep the
recurrent span fixed across iterations, leaving
a question open:
\emph{Must every iteration traverse the entire
block, or can recurrent computation be allocated
more efficiently under a fixed budget?}

\begin{figure*}[t]
\centering
\includegraphics[width=\textwidth]{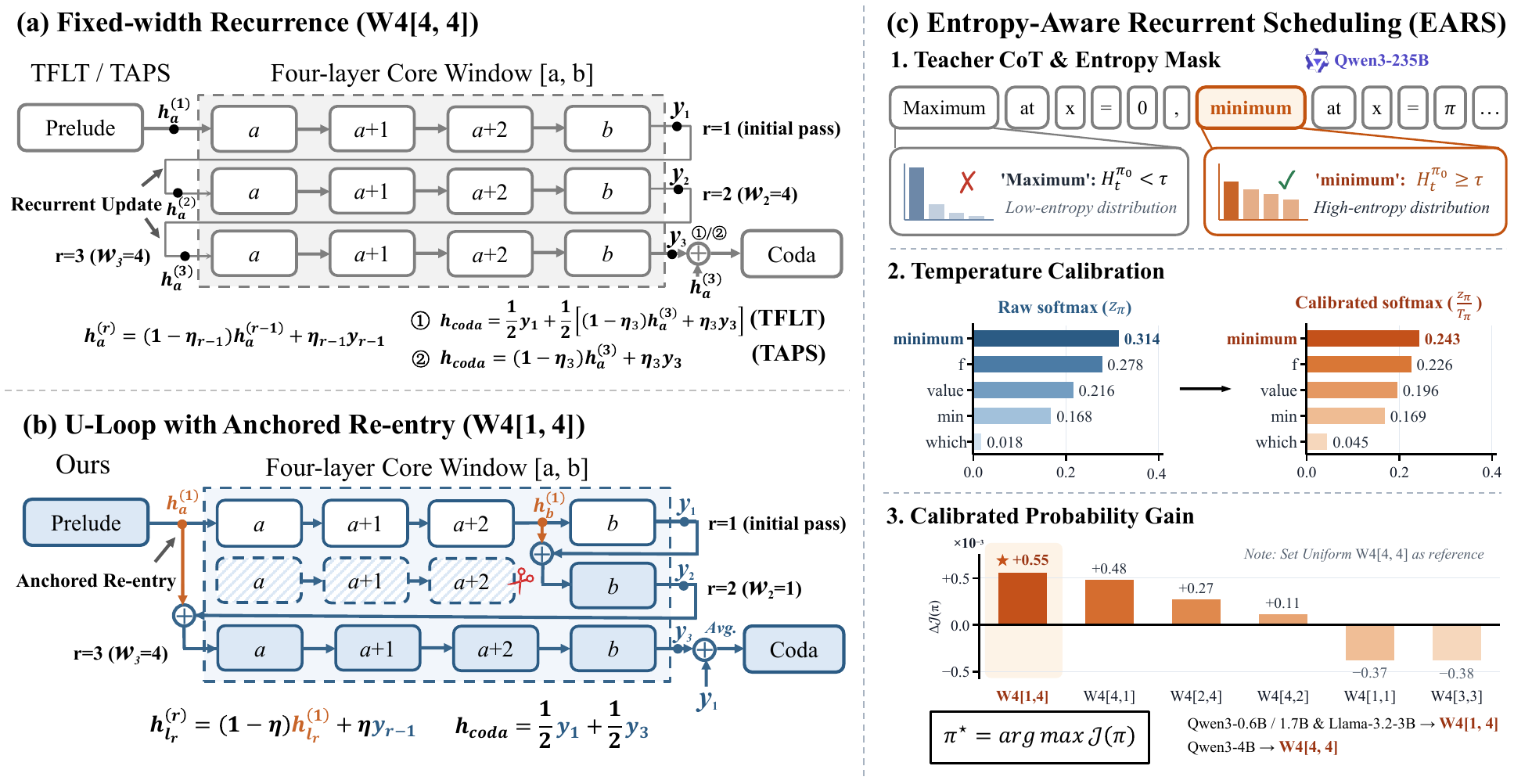}
\caption{\textbf{Overview of U-Loop and EARS.}
\textbf{(a)} Fixed-width recurrence repeatedly executes
the same Core with fixed or adaptive step sizes, as in
TFLT and TAPS, respectively.
\textbf{(b)} U-Loop allows recurrent spans to contract
and expand while sharing a common terminal layer.
Anchored re-entry incorporates depth-matched initial-pass
hidden states into recurrent updates, and the initial
and final Core outputs are averaged before entering
the Coda.
The illustrated schedule \texttt{W4[1,4]} reduces
additional recurrent layer calls from eight to five
($37.5\%$) compared with full repetition.
\textbf{(c)} EARS identifies high-entropy positions
using the frozen backbone, calibrates candidate
probabilities on teacher trajectories, and selects
the recurrent schedule based on calibrated probability
gains without downstream autoregressive evaluation.}
\label{fig:pipeline}
\end{figure*}

To answer this question, we introduce
\textbf{U-Loop}, a training-free, non-uniform
recurrent architecture that fixes the terminal
layer of a recurrent block while allowing the
starting layer to vary across iterations.
As illustrated in Figure~\ref{fig:pipeline},
each recurrent iteration executes a suffix of
the block, allowing the recurrent span to
contract and expand.
TFLT and TAPS interpolate the input and output
of the previous iteration to construct the next
iteration input \citep{chen2026tflt,wang2026taps}.
However, when the recurrent span expands,
the previous iteration cannot provide input state
at the corresponding entry depth.
We therefore introduce \emph{anchored re-entry},
which combines the previous iteration's output
with the initial-pass input at the current
entry depth.
This enables revisits of previously skipped
layers while mitigating representational drift.
By reusing initial-pass key–value (KV) states, U-Loop maintains the same persistent KV cache size as the frozen backbone.

The flexibility of U-Loop introduces an
exponentially growing schedule space.
For a $W$-layer block with $K{-}1$ additional
iterations, there are $W^{K-1}$ candidate
schedules, yielding $16$ at $K{=}3$ and $64$
at $K{=}4$ for $W{=}4$.
Evaluating every candidate on downstream
benchmarks is prohibitively expensive.
Prior work employs temperature-calibrated
perplexity (PPL) to select loop placements, accounting
for logit scale changes induced by recurrence
\citep{guo2017calibration,sukthanker2026free}.
However, averaging over all token positions
can obscure improvements at high-entropy
positions that are particularly informative
for reasoning \citep{wang2025highentropy}.
We therefore propose
\textbf{Entropy-Aware Recurrent Scheduling (EARS)},
an offline scheduling method that ranks candidates
by calibrated probability gains over the frozen
backbone at high-entropy positions.

We evaluate U-Loop and EARS on four models from the Qwen3 and Llama-3.2 families across nine benchmarks covering question answering, multi-step reasoning, mathematics, code generation, and knowledge-intensive tasks.
Under a budget of up to eight additional
layer calls, EARS selects a contract-then-expand
schedule on three of the four models, reducing
additional recurrent layer calls by $37.5\%$
relative to full-block repetition.
As shown in Table~\ref{tab:main-baselines},
U-Loop achieves the highest average scores
on every model. U-Loop
improves HotpotQA by $+6.64$~pp on Qwen3-1.7B,
MMLU by $+2.19$~pp on Qwen3-0.6B, and
MATH-500 and BBH by $+4.60$ and $+3.52$~pp on Llama-3.2-3B compared to the frozen backbone. 
We further extend recurrence to $K{=}4$ on Qwen3-1.7B,
and find that EARS maintains a cross-split rank correlation of
$\rho{=}0.946$ across 64 candidate schedules.
Moreover, under a fixed budget of nine additional layer calls,
EARS identifies the best-performing schedule among
all ten feasible candidates, outperforming uniform
recurrence by $+2.24$~pp over four generation benchmarks.

Our main contributions are threefold:

\begin{itemize}
  \item \textbf{Non-uniform recurrent architecture (U-Loop).} We generalize fixed-width looping to variable recurrent spans with a common terminal layer. We also introduce anchored re-entry, which combines the initial-pass input at each entry layer with the previous output to limit representation drift across iterations.

  \item \textbf{Offline schedule selection (EARS).}
We propose an entropy-aware metric that ranks
recurrent schedules by calibrated probability
gains on reference tokens at
high-entropy positions, enabling offline schedule
selection without downstream benchmark evaluations.
  
  \item \textbf{Systematic evaluation and analysis.}
We evaluate accuracy and inference costs across four models and nine benchmarks and reveal a recurring contract-then-expand pattern, showing that non-uniform schedules can improve accuracy under matched budgets.
\end{itemize}

\section{Related Work}
\label{sec:related}

\paragraph{Looped Transformers.}
Pretraining with recurrence allows shared layers to adapt to repeated execution
\citep{geiping2025scaling,zhu2025ouro}, though under a fixed training budget
the gains depend on which layers are repeated and how often
\citep{ekbote2026loop,huang2026towards}.
Rather than pretraining from scratch, recurrence can also be introduced into
existing models through continued training
\citep{mcleish2026retrofitted,park2026loopus}, with adaptations ranging from
depth-specific low-rank modules \citep{bae2025relaxed} to learned residual gates
\citep{chen2026uploop}.
Even without further training, repeating intermediate layers can improve
reasoning performance \citep{lys2026inner,chen2026tflt}, although its
accuracy--compute trade-off remains tight under a fixed inference budget
\citep{sukthanker2026free}. We allow recurrent spans to vary across iterations to improve the accuracy–compute trade-off.

\paragraph{Recurrent State Updates.}
Trained methods include direct reuse of the previous
output \citep{zhu2025ouro} or integration of the
original input at each iteration
\citep{yang2024looped,geiping2025scaling}.
Other designs interpolate between inputs and
outputs of the same iteration \citep{li2026rectified} or attend to
earlier states and residual updates
\citep{yao2026arloop,ouyang2026loopback,
wang2026recurtrace,zhao2026loopres}.
Training-free methods regularize recurrent updates
by interpolating cached hidden states
\citep{lys2026inner} or combining inputs and
outputs with fixed or adaptive step sizes
\citep{chen2026tflt,wang2026taps}. 
U-Loop anchors each recurrent input to the
initial-pass state at the same depth to
mitigate representational drift.

\paragraph{Layer Selection and Recurrent Scheduling.}
At inference time, learned routing methods range from
selecting tokens for individual layers and
recurrent blocks \citep{raposo2024mixture,
bae2025recursions} to determining which groups
of layers to skip or repeat for each input \citep{li2026polar}.
Predictive entropy is also used to trigger additional
iterations during decoding
\citep{bhattacharjee2026eglr}.
For schedules shared across inputs, downstream
evaluations can guide offline search
\citep{chen2026programs}.
Alternatively, \citet{sukthanker2026free} rank
loop placements by perplexity after
temperature calibration \citep{guo2017calibration}.
Building on these and evidence
that high-entropy positions are particularly
informative for reasoning \citep{wang2025highentropy},
EARS ranks schedules by calibrated probability
gains at positions where
the backbone exhibits high predictive entropy.

\paragraph{KV Cache Reuse.}
KV sharing reduces memory usage across layers
\citep{brandon2024cross} or across iterations
of the same layer \citep{bae2025recursions,
prairie2026benice,licakova2026architectures}.
When a layer runs multiple times per token,
cache policies differ in which states persist.
Some retain initial- or final-iteration states
\citep{yang2026loom,ladhak2026one}, while others
pair a shared cache with iteration-specific
local windows \citep{monea2026surprising} or
derive KV states from recurrently updated
latent states \citep{conchello2026melt}.
Given that U-Loop's initial pass covers the entire
recurrent block independent of schedule,
we reuse its KV states for previous tokens
and recompute them for the current token
at each iteration.

\section{Method}
\label{sec:method}

U-Loop introduces non-uniform recurrence into
a frozen Transformer and uses EARS for offline
schedule selection.
Following \citet{geiping2025scaling}, we call
the recurrent block the \emph{Core} and the
layers before and after it the \emph{Prelude}
and \emph{Coda}, respectively.
Let $K$ denote the 
number of iterations, including the
initial pass and $K-1$ additional iterations.

\subsection{Non-Uniform Recurrent Iterations}
\label{sec:method-taper}

Consider a frozen decoder-only Transformer with
$L$ layers and residual updates
$T_\ell(h)=h+F_\ell(h)$.
The Core spans layers $[a,b]$, has width
$W=b-a+1$, and computes
\begin{equation}
  g_{a:b} = T_b \circ \cdots \circ T_a.
  \label{eq:block}
\end{equation}
The Prelude spans layers $0$ to $a-1$ and
the Coda spans layers $b+1$ to $L-1$.
Both run once per token, regardless of
the recurrent schedule.
Standard decoding executes all $L$ layers
once per token.
Under fixed-width training-free recurrence
\citep{chen2026tflt,wang2026taps}, each of
the $K-1$ additional iterations traverses
the entire Core.
This adds $(K-1)W$ layer calls, bringing
the total layer calls to $L+(K-1)W$ per token.

Fixed-width recurrence allocates the same
amount of computation to each iteration,
although the contribution of individual layers
may vary across iterations.
To accommodate such variation while preserving
a fixed interface with the frozen Coda,
U-Loop keeps the terminal layer $b$ fixed
and assigns each recurrent iteration
$r\in\{2,\ldots,K\}$ a variable-width suffix as
\begin{equation}
  \mathcal{I}_r = [\ell_r, b], \quad \ell_r = b - w_r + 1 \in [a, b],
  \label{eq:spans}
\end{equation}
specified by the width schedule
$\pi=(w_2,\ldots,w_K)\in\{1,\ldots,W\}^{K-1}$.
We define $g_1=g_{a:b}$ for the initial forward pass
and $g_r=g_{\ell_r:b}$ for $r=2,\ldots,K$.
For a Core with $W{=}i$, let \texttt{Wi[}$w_2,\dots,w_K$\texttt{]} denote the schedule $\pi$ with the initial forward pass. Without imposing monotonicity across iterations, the $W^{K-1}$ schedules subsume uniform repetition such as \texttt{W4[4,4]}, contracting schedules such as \texttt{W4[4,2]}, and contract-then-expand schedules such as \texttt{W4[1,4]}, yielding $16$ candidates at $K{=}3$ and $64$ at $K{=}4$. The additional recurrent compute and total layer calls per recurrent token are
\begin{equation}
  B(\pi) = \sum_{r=2}^{K} w_r, \quad C(\pi) = L + B(\pi).
  \label{eq:budget}
\end{equation}

\subsection{Anchored Re-entry and Coda Input}
\label{sec:method-reentry}

In iteration $r$, let $h_{\ell}^{(r)}$ be the input hidden state of layer $\ell$, and let $y_r$ denote
the output at the common terminal layer.
The starting layer is denoted by
$\ell_r$, with $\ell_1=a$ denoting the initial entry layer.
The active span at iteration $r$ is
$[\ell_r,b]$.

For fixed-width recurrence, Training-Free Looped
Transformers \citep{chen2026tflt} employ damped
recurrent updates, while TAPS \citep{wang2026taps}
adaptively adjusts the update scale across iterations.
These updates can be expressed in a common form as
\begin{equation}
  h_{\ell_r}^{(r)}
  = (1-\eta_{r-1})h_{\ell_{r-1}}^{(r-1)}
  + \eta_{r-1}y_{r-1},
  \label{eq:rolling-reentry}
\end{equation}
where $\eta_{r-1}$ controls the magnitude of the
recurrent update.

However, when the recurrent span expands, the previous iteration has no hidden state at the new entry depth. Applying Eq.~\ref{eq:rolling-reentry} directly therefore combines representations from different depths. Successive updates may further amplify deviations from the initial-pass representations.

Motivated by these observations, we introduce
\emph{anchored re-entry}, which integrates the initial-pass hidden state at the corresponding entry layer and the previous iteration output. For each subsequent iteration $r \in \{2,\dots,K\}$,
we compute
\begin{equation}
  h_{\ell_r}^{(r)}
  = (1-\eta)h_{\ell_r}^{(1)}
  + \eta y_{r-1},
  \label{eq:reentry}
\end{equation}
where $y_{r-1} = g_{r-1}\!\left(h_{\ell_{r-1}}^{(r-1)}\right)$ and $\eta=\frac{1}{K}$.

Since the initial forward pass traverses every layer, the corresponding initial-pass hidden state
is available regardless of the preceding recurrent span.
This enables both contraction and expansion across
iterations. Furthermore, the deviation from the
initial-pass hidden state satisfies
\begin{equation}
  \left\|h_{\ell_r}^{(r)}-h_{\ell_r}^{(1)}\right\|
  =
  \eta\left\|y_{r-1}-h_{\ell_r}^{(1)}\right\|,
\end{equation}
providing an explicit constraint on the magnitude
of the re-entry deviation without introducing
additional parameters.

After the final recurrent iteration, we average
the initial-pass and final-iteration outputs at the
common terminal layer, taking the result as the Coda input
\begin{equation}
  h_{\mathrm{Coda}} = \frac{1}{2}y_1 + \frac{1}{2}y_K,
  \label{eq:readout}
\end{equation}
and execute the remaining layers as usual.

\subsection{Entropy-Aware Recurrent Scheduling}
\label{sec:method-ears}

Exhaustively evaluating all $W^{K-1}$ schedules through downstream benchmarks is expensive and faces a risk of overfitting, while simply aggregating negative log-likelihood of the full sequence suffers from the dominance of low-entropy tokens and variations in logit scale \citep{guo2017calibration,wang2025highentropy}. We therefore introduce \textbf{Entropy-Aware Recurrent Scheduling (EARS)}, an offline strategy that selects a schedule $\pi^\star$ under a maximum compute budget $B_{\max}$ without evaluating on downstream benchmarks.

EARS operates on a fixed corpus of teacher-generated
reasoning trajectories, partitioned into disjoint
calibration $\mathcal{D}_{\mathrm{cal}}$, selection
$\mathcal{D}_{\mathrm{sel}}$, and held-out
$\mathcal{D}_{\mathrm{held}}$ splits.
For each model, we format the prompts using its native
chat template.
We then evaluate all budget-feasible candidates
$\Pi_{B_{\max}}=\{\pi:B(\pi)\leq B_{\max}\}$
on the same trajectories using teacher forcing.
Let $v_{i,t}$ denote the teacher token at position
$t$ of trajectory $i$, and let $z^{\pi}_{i,t}$
denote the corresponding logits under schedule $\pi$.
Let $\pi_0$ denote the frozen backbone
with $K=1$ and $B(\pi_0)=0$.
For each $\pi\in\Pi_{B_{\max}}\cup\{\pi_0\}$,
we fit a scalar temperature $T_\pi$ on
$\mathcal{D}_{\mathrm{cal}}$ by minimizing
trajectory-averaged token negative
log-likelihood, obtaining calibrated
probabilities
\begin{equation}
  \tilde{p}^{\pi}_{i,t}
  = \operatorname{softmax} \left( \frac{z^{\pi}_{i,t}}{T_\pi} \right).
\end{equation}

We compute the Shannon entropy $H^{\pi_0}_{i,t}$ of the frozen backbone's uncalibrated next-token distribution and produce a shared mask $\mathcal{M}_i = \{t : H^{\pi_0}_{i,t} \ge \tau\}$ with $\tau{=}0.5$. See Appendix~\ref{app:ears-objective}
for calibration and scoring details. EARS ranks candidates on $\mathcal{D}_{\mathrm{sel}}$ by trajectory-averaged calibrated probability gain over the backbone:
\begin{equation}
  \mathcal{J}(\pi) = \frac{1}{|\mathcal{D}_{\mathrm{sel}}|} \sum_{i \in \mathcal{D}_{\mathrm{sel}}} \frac{1}{|\mathcal{M}_i|} \sum_{t \in \mathcal{M}_i} \Bigl[\tilde{p}^{\pi}_{i,t}(v_{i,t}) - \tilde{p}^{\pi_0}_{i,t}(v_{i,t}) \Bigr],
  \label{eq:ears}
\end{equation}
and selects $\pi^\star = \arg\max_{\pi \in \Pi_{B_{\max}}} \mathcal{J}(\pi)$, freezing $\pi^\star$ before all downstream evaluation while reserving $\mathcal{D}_{\mathrm{held}}$ rigorously for cross-split ranking stability checks.

\paragraph{Inference Cost and KV Cache.}

For autoregressive generation, the first $P-1$ prompt
tokens are processed once through the native $L$-layer
backbone. The final prompt token is processed under
the recurrent schedule, requiring $C(\pi)$ layer calls
per position. Thus, generating $m$ tokens from a prompt
of length $P$ incurs
\begin{equation}
  N_{\mathrm{layer}}(P,m;\pi)
  = L(P-1) + mC(\pi),
  \label{eq:layer-calls}
\end{equation}
where $C(\pi)=L+B(\pi)$ is defined in Eq.~\ref{eq:budget}.
We retain only initial-pass KV entries in the
persistent cache.
Consequently, for a fixed sequence length,
persistent KV-cache storage remains constant
as the number of iterations $K$ increases or
the schedule $\pi$ changes.
We report inference latency and throughput
in Section~\ref{sec:efficiency}.
\begingroup
\setlength{\dbltextfloatsep}{10pt plus 2pt minus 2pt}
\begingroup
\setlength{\textfloatsep}{10pt plus 2pt minus 2pt}
\setlength{\floatsep}{8pt plus 2pt minus 2pt}
\setlength{\intextsep}{8pt plus 2pt minus 2pt}
\captionsetup{skip=5pt}
\section{Experiments}
\label{sec:experiments}

\subsection{Experimental Setup}
\label{sec:setup}

\begin{table*}[t]
\caption{\textbf{U-Loop with EARS vs.\ training-free baselines (\%).}
Shaded rows mark the schedules selected by EARS from
16 candidates under an additional layer-call budget of
$B_{\max}=8$, yielding \texttt{W4[1,4]} on the three
28-layer models and \texttt{W4[4,4]} on Qwen3-4B.
The Calls column reports decoder-layer evaluations
per recurrent token. EGLR uses a single entropy-gated rollout instead of EGLR-SC with
cross-configuration voting for fair comparison.
HE+ and MBPP+ report EvalPlus pass@1 on HumanEval+
and MBPP+, respectively.
Avg.\ is the equal-weight mean across all nine benchmarks.
Within each model and score column, the best and
second-best results are highlighted in bold and
underline, respectively; ties at displayed precision
share the same rank.}
\label{tab:main-baselines}
\centering
\footnotesize
\setlength{\tabcolsep}{3.6pt}
\begin{tabular}{@{}llrrrrrrrrrrr@{}}
\toprule
& & & \multicolumn{6}{c}{Generation} & \multicolumn{3}{c}{Likelihood} & \\
\cmidrule(lr){4-9}\cmidrule(lr){10-12}
Model & Method & Calls & HPQA & BBH & HE+ & MBPP+ & GSM8K & MATH & MMLU & GPQA & ARC-C & Avg. \\
\midrule
Qwen3-0.6B & Frozen Base & 28 & \underline{28.42} & \textbf{52.78} & \underline{35.37} & \textbf{39.42} & \underline{75.97} & 74.20 & 40.14 & \textbf{29.91} & \textbf{40.19} & \underline{46.26} \\
 & TFLT & 36 & 28.22 & \underline{52.69} & 34.76 & 35.98 & 75.89 & 73.00 & 41.87 & 27.01 & \underline{40.10} & 45.50 \\
 & TAPS & 36 & \textbf{29.59} & 48.89 & 31.71 & 34.39 & 75.36 & 70.80 & \textbf{42.67} & 26.79 & \underline{40.10} & 44.48 \\
 & EGLR & 28--40 & 27.05 & 50.65 & \textbf{37.80} & 36.77 & \textbf{77.33} & \textbf{75.80} & 40.31 & \underline{29.02} & 39.68 & 46.05 \\
\rowcolor{taperblue} & \textbf{U-Loop} & 33 & 28.13 & 52.59 & \textbf{37.80} & \underline{38.62} & \underline{75.97} & \underline{74.80} & \underline{42.32} & 28.13 & \underline{40.10} & \textbf{46.50} \\
\midrule
Qwen3-1.7B & Frozen Base & 28 & 33.50 & \underline{70.09} & \underline{64.02} & 50.53 & \textbf{89.92} & \underline{90.80} & 55.35 & \underline{28.79} & \underline{52.82} & 59.54 \\
 & TFLT & 36 & \underline{35.35} & 70.00 & \textbf{65.24} & \underline{51.32} & 89.08 & \underline{90.80} & \underline{55.90} & \textbf{29.24} & \textbf{52.90} & \underline{59.98} \\
 & TAPS & 36 & 32.52 & 69.17 & \textbf{65.24} & 50.00 & \underline{89.69} & 90.40 & 55.84 & 28.35 & 51.71 & 59.21 \\
 & EGLR & 28--40 & 33.20 & \textbf{70.83} & 63.41 & 51.06 & \textbf{89.92} & \underline{90.80} & 55.41 & 28.57 & \underline{52.82} & 59.56 \\
\rowcolor{taperblue} & \textbf{U-Loop} & 33 & \textbf{40.14} & 69.72 & 60.98 & \textbf{52.12} & 89.54 & \textbf{91.00} & \textbf{56.26} & 28.57 & 52.73 & \textbf{60.12} \\
\midrule
Qwen3-4B & Frozen Base & 36 & \underline{55.27} & \textbf{86.39} & 76.22 & \underline{57.94} & \underline{95.00} & 96.20 & 68.38 & 33.26 & \textbf{63.05} & \underline{70.19} \\
 & TFLT & 44 & 54.00 & \underline{86.02} & 74.39 & \textbf{58.99} & \textbf{95.38} & 96.20 & \underline{69.16} & \underline{34.38} & \underline{62.88} & 70.16 \\
 & TAPS & 44 & 54.69 & 85.46 & 74.39 & 57.41 & 94.77 & \underline{96.40} & \textbf{69.56} & \textbf{36.61} & 62.46 & \underline{70.19} \\
 & EGLR & 36--48 & 54.39 & 84.91 & \underline{77.44} & 56.88 & 94.92 & \textbf{97.40} & 68.25 & 34.15 & 62.20 & 70.06 \\
\rowcolor{taperblue} & \textbf{U-Loop} & 44 & \textbf{55.96} & \textbf{86.39} & \textbf{78.05} & 57.41 & 94.84 & 96.20 & 69.14 & \underline{34.38} & 62.12 & \textbf{70.50} \\
\midrule
Llama-3.2-3B & Frozen Base & 28 & \underline{37.21} & 37.04 & \textbf{51.83} & 55.56 & \underline{77.63} & 43.00 & \textbf{62.25} & \underline{30.36} & \textbf{53.16} & 49.78 \\
 & TFLT & 36 & \underline{37.21} & 37.78 & \underline{50.00} & 55.82 & 76.88 & \underline{46.00} & \underline{62.18} & \textbf{31.25} & 52.39 & \underline{49.94} \\
 & TAPS & 36 & 35.35 & \underline{38.52} & 46.95 & 54.76 & 77.10 & 45.20 & 61.84 & \underline{30.36} & 51.88 & 49.11 \\
 & EGLR & 28--40 & 36.72 & 35.93 & 49.39 & \underline{56.61} & \textbf{77.71} & 45.20 & 62.14 & \textbf{31.25} & 52.30 & 49.69 \\
\rowcolor{taperblue} & \textbf{U-Loop} & 33 & \textbf{39.45} & \textbf{40.56} & 49.39 & \textbf{57.14} & 77.56 & \textbf{47.60} & 62.04 & 29.69 & \underline{52.56} & \textbf{50.67} \\
 
\bottomrule
\end{tabular}
\end{table*}

\begin{figure*}[t]
\centering
\includegraphics[width=\textwidth]{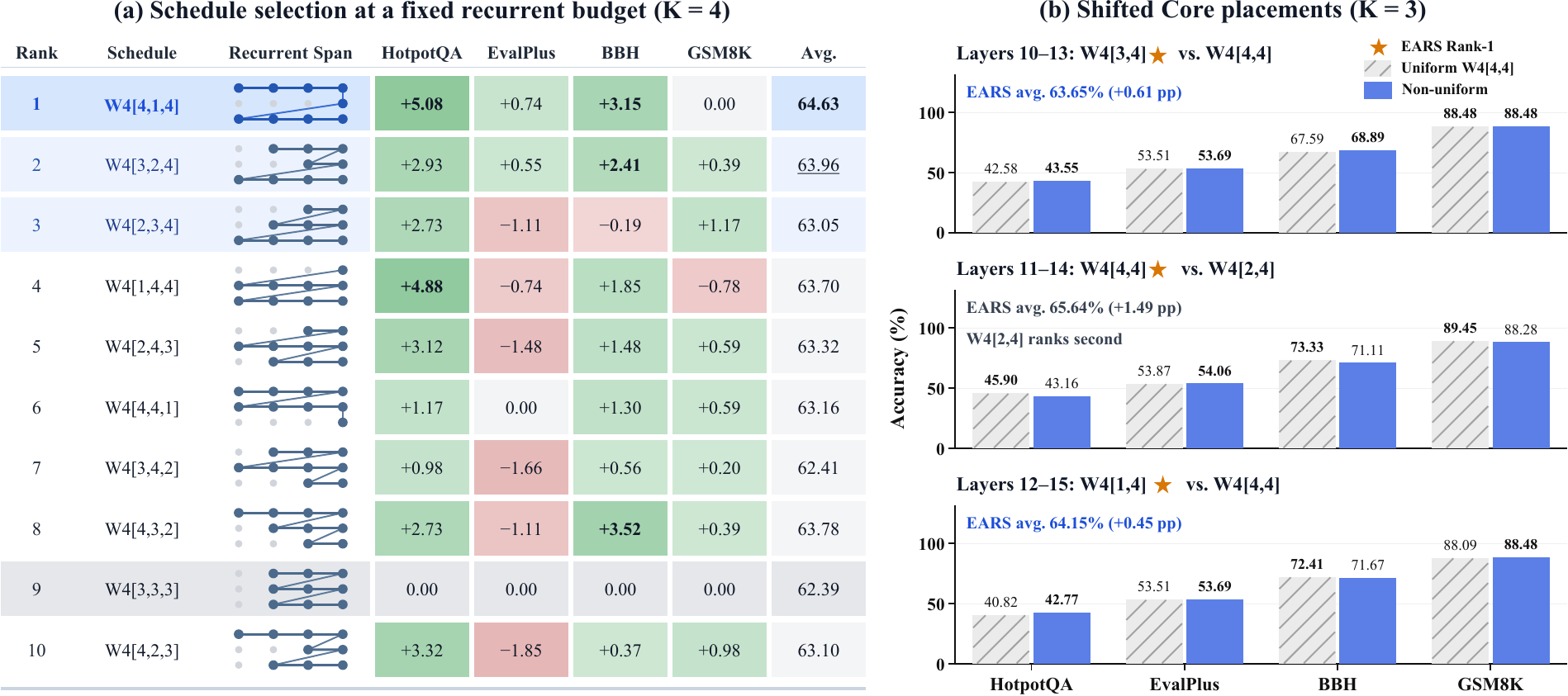}
\caption{\textbf{Schedule selection with deeper recurrence
and varying Core windows on Qwen3-1.7B.}
\textbf{(a)} All ten schedules satisfying $B(\pi)=9$
at $K=4$, ordered by their EARS rankings.
The benchmark columns report accuracy differences
in percentage points relative to uniform recurrence
\texttt{W4[3,3,3]}, while Avg.\ reports the absolute
four-task mean.
EARS selects \texttt{W4[4,1,4]}, which achieves
the highest average accuracy of $64.63\%$,
outperforming uniform recurrence by $+2.24$~pp.
The EARS ranking and downstream performance ranking
have a Spearman correlation of $\rho{=}0.612$.
\textbf{(b)} Schedule comparisons at $K{=}3$
under three different Core placements.
Stars indicate the top-ranked schedules selected by EARS,
each with a higher observed mean than its evaluated alternative.
Both evaluations cover
HotpotQA-512, EvalPlus-542, BBH-540, and GSM8K-512.}
\label{fig:k4-schedule}
\end{figure*}

\paragraph{Backbone and Schedule Selection.}
We evaluate U-Loop on four frozen pretrained models,
including Qwen3-0.6B, 1.7B, and 4B
\citep{yang2025qwen3} and Llama-3.2-3B-Instruct
(hereafter Llama-3.2-3B) \citep{grattafiori2024llama3}.
We fix the four-layer Core window to layers $[12,15]$
for the three 28-layer models and $[15,18]$
for Qwen3-4B.
By default, we use three iterations
and select one of 16 candidate schedules using EARS.
We use 40 Qwen3-235B reasoning trajectories for
temperature calibration, 158 for schedule selection,
and another 158 for held-out evaluation.
The selected schedule is fixed
across all downstream benchmark evaluations.

\paragraph{Benchmarks and Evaluation.}
We evaluate nine benchmarks covering open-domain
question answering, reasoning, code generation,
mathematics, and knowledge-intensive tasks,
with 20,127 evaluation questions per model.
For HotpotQA \citep{yang2018hotpotqa},
BBH \citep{suzgun2023bbh},
GSM8K \citep{cobbe2021gsm8k}, and MATH-500
\citep{hendrycks2021math,lightman2023verify},
we generate one sampled response per question
with Thinking enabled for Qwen3.
HumanEval+ and MBPP+ \citep{liu2023evalplus}
are evaluated using greedy decoding with Thinking disabled.
We use likelihood-based scoring for MMLU
\citep{hendrycks2021mmlu}, GPQA Main
\citep{rein2024gpqa}, and ARC-Challenge
\citep{clark2018arc}.
We report individual benchmark scores and their
unweighted mean scores in Table~\ref{tab:main-baselines}.

\paragraph{Baselines.}
We compare U-Loop against the frozen backbone,
Training-Free Looped Transformers
\citep{chen2026tflt}, TAPS \citep{wang2026taps},
and EGLR \citep{bhattacharjee2026eglr}.
Table~\ref{tab:recurrence-matrix} summarizes
their recurrent computation and inference strategies.
For evaluation protocols and details, please refer to Appendices~\ref{app:protocol} and~\ref{app:implementation}.

\begin{table}[tb]
\caption{\textbf{Comparison of recurrent Transformer designs.}
(1) Training-free;
(2) iteration-dependent active span width
within a shared recurrent block;
(3) schedule selection without downstream benchmark evaluations;
(4) initial-pass hidden state anchoring at re-entry;
(5) prompt prefill without recurrence during generation with single-slot persistent KV.
Dashes indicate unspecified.}
\label{tab:recurrence-matrix}
\centering\footnotesize
\newcommand{\yes}{\textcolor{green!44!black}{$\checkmark$}}
\newcommand{\no}{\textcolor{red!65!black}{$\times$}}
\setlength{\tabcolsep}{3.0pt}
\renewcommand{\arraystretch}{0.92}
\begin{tabular}{@{}lccccc@{}}
\toprule
Method & (1) & (2) & (3) & (4) & (5)\\
\midrule
\multicolumn{6}{l}{\emph{Trained recurrence}}\\
Huginn \citep{geiping2025scaling} & \no & \no & \no & \no & \no\\
MoR \citep{bae2025recursions} & \no & \no & \no & \no & \no\\
\midrule
\multicolumn{6}{l}{\emph{Training-free recurrence}}\\
Inner Loop \citep{lys2026inner} & \yes & \no & \no & \yes & \no\\
TFLT \citep{chen2026tflt} & \yes & \no & \no & \no & \no\\
TAPS \citep{wang2026taps} & \yes & \no & \no & \no & \no\\
EGLR \citep{bhattacharjee2026eglr} & \yes & \no & \no & \yes & \yes\\
ELP \citep{chen2026programs} & \yes & \no & \no & -- & \no\\
\midrule
\textbf{U-Loop + EARS} & \yes & \yes & \yes & \yes & \yes\\
\bottomrule
\end{tabular}
\end{table}

\subsection{Main Results}
\label{sec:main-results}

As shown in Table~\ref{tab:main-baselines}, U-Loop
with EARS-selected schedules achieves the highest
nine-benchmark average across all four models.
For the three 28-layer models, EARS selects the
contract-then-expand schedule \texttt{W4[1,4]},
revisiting only the terminal layer in the first recurrent
iteration and traversing all four layers in the second iteration.
This reduces additional recurrent layer calls by $37.5\%$
relative to fixed-width recurrence.
For Qwen3-4B, EARS selects full repetition
\texttt{W4[4,4]}, demonstrating that EARS
is not restricted to contract-then-expand schedules.

U-Loop achieves notable improvements across both
model families, particularly on multi-step reasoning
and question-answering benchmarks.
On Llama-3.2-3B, U-Loop improves BBH by $+3.52$~pp,
MATH-500 by $+4.60$~pp, and HotpotQA by $+2.25$~pp
over the frozen backbone, raising the nine-benchmark
average from $49.78\%$ to $50.67\%$.
On Qwen3-0.6B, U-Loop improves MMLU by $+2.19$~pp
but reduces GPQA Main accuracy by $1.79$~pp.
On Qwen3-1.7B, U-Loop improves HotpotQA by
$+6.64$~pp while achieving the highest scores
on MBPP+, MATH-500, and MMLU.
On Qwen3-4B, U-Loop improves average accuracy
by $+0.31$~pp over the frozen backbone while
matching the computational depth of TFLT and TAPS.

Compared with existing training-free baselines,
U-Loop achieves a higher nine-benchmark average
on each of the four models in
Table~\ref{tab:main-baselines}.
The largest gains over fixed-width recurrence
are observed on Qwen3-0.6B, where U-Loop
outperforms TFLT and TAPS by $+0.99$ and $+2.02$~pp,
respectively, while requiring three fewer
layer calls per decoding step.
U-Loop also outperforms EGLR by 0.44--0.97~pp
in average accuracy across all four models.
U-Loop also ranks first on all four models
when averaging over the six generation benchmarks. These results demonstrate the benefits of
flexible recurrent computation allocation.
Appendix~\ref{app:ears-evaluation}
reports paired differences and confidence intervals.

\subsection{Schedule Selection Beyond the Default Setting}
\label{sec:matched}

\paragraph{Scaling to deeper recurrence.}
Increasing $K$ from $3$ to $4$ expands the schedule
space from $16$ to $64$ candidates.
On Qwen3-1.7B, EARS achieves a Spearman correlation
of $\rho{=}0.946$ between the schedule rankings on
the selection and held-out splits.
We evaluate all ten candidate schedules satisfying
$B(\pi)=9$ on four generation benchmarks.
As shown in Figure~\ref{fig:k4-schedule}a,
the two highest-ranked schedules under EARS, \texttt{W4[4,1,4]} and \texttt{W4[3,2,4]}, also achieve the two highest observed downstream accuracies.
The correlation between EARS rankings and
downstream performance reaches $\rho{=}0.612$.
The top-ranked \texttt{W4[4,1,4]} outperforms
uniform recurrence \texttt{W4[3,3,3]} by $+2.24$~pp.
It also surpasses \texttt{W4[1,4,4]} and
\texttt{W4[4,4,1]}, suggesting that the order of
recurrent computation matters.

\paragraph{Varying Core placement.}
We further evaluate EARS on Qwen3-1.7B by
shifting the four-layer Core while keeping
$K{=}3$ fixed.
As shown in Figure~\ref{fig:k4-schedule}b,
EARS selects non-uniform schedules at $[10,13]$
and $[12,15]$, but favors full repetition at
$[11,14]$.
We compare each selected schedule against full
repetition or the second-ranked schedule when
full repetition ranks first.
In all three windows, the EARS-selected schedule
achieves a higher observed average accuracy than
its evaluated alternative.
Appendix Table~\ref{tab:placement-a800} provides further details.

\paragraph{Extending Core width.}
We extend EARS to six-layer and eight-layer Cores
on Qwen3-1.7B while keeping $K{=}3$ fixed.
We evaluate the top-5 schedules
within $[12,17]$ and $[10,17]$, respectively.
EARS selects \texttt{W6[6,2]} for $[12, 17]$, which achieves
the highest average accuracy among the five
candidate schedules, whereas the selected \texttt{W8[8,2]} for $[10, 17]$ ranks third, $0.33$~pp behind the best schedule.
Further details are provided in
Appendix~\ref{app:window-sweep}.

\subsection{Ablation Studies}
\label{sec:ablations}

\paragraph{Anchored re-entry.}
\begin{figure}[!htb]
\centering
\includegraphics[width=\columnwidth]{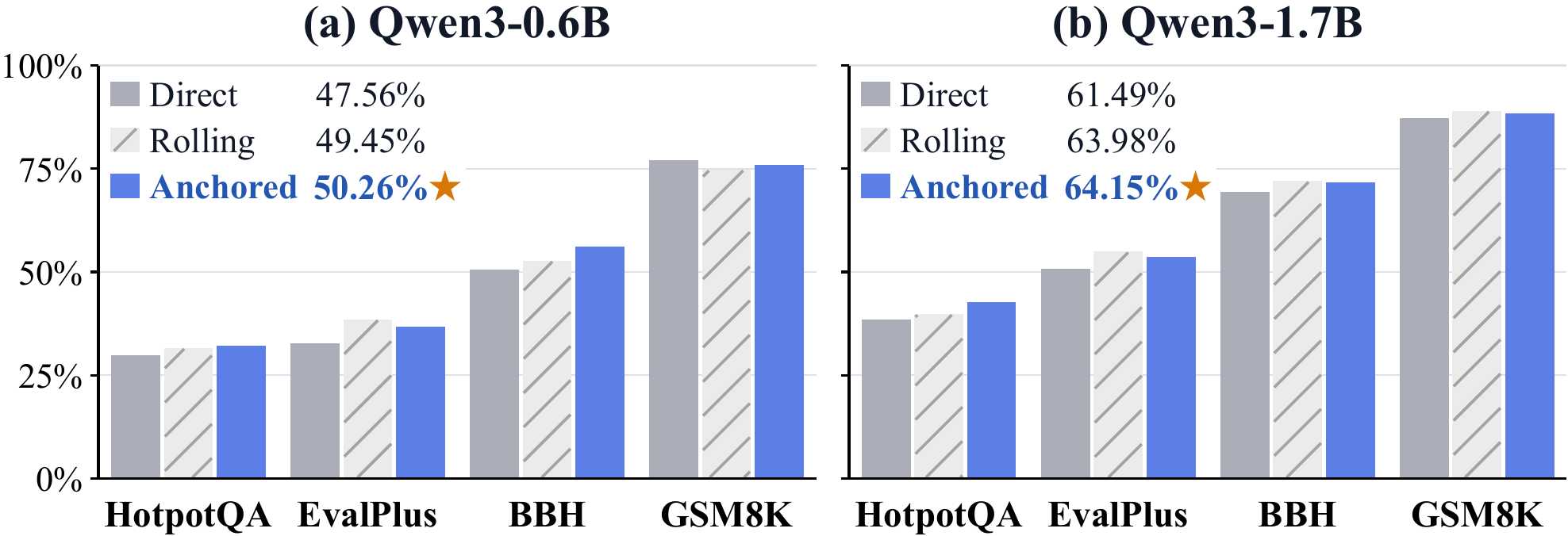}
\caption{\textbf{Re-entry ablation.} We compare anchored re-entry with two variants across Qwen3-0.6B and Qwen3-1.7B on four benchmarks using the \texttt{W4[1,4]} schedule. Stars mark the best mean score. Detailed numbers are provided in Appendix Table~\ref{tab:w414-reentry-gen4}. }
\label{fig:reentry}
\end{figure}

We compare anchored re-entry with two alternatives
under the \texttt{W4[1,4]} schedule.
Direct re-entry uses $h_{\ell_r}^{(r)} = y_{r-1}$,
while rolling re-entry uses
$h_{\ell_r}^{(r)} = (1-\eta)h_{\ell_{r-1}}^{(r-1)}
+ \eta y_{r-1}$.
As shown in Figure~\ref{fig:reentry}, anchored
re-entry achieves the highest average accuracy
on both models, outperforming direct re-entry
by $+2.70$ and $+2.66$~pp while remaining comparable
to rolling re-entry.
We further discover that at the final Core output, anchored re-entry
reduces the relative 
Euclidean deviation from
the initial-pass output by $18.42\%$ and $16.75\%$
over rolling re-entry on Qwen3-0.6B and
Qwen3-1.7B, respectively.
Although all three variants require 33 layer calls
per decoding step, anchored re-entry produces
shorter responses on average, resulting in
$31.5$--$37.7\%$ fewer decoding layer calls
per question than direct re-entry and
$2.6$--$6.9\%$ fewer than rolling re-entry, demonstrating the benefits of depth-matched
initial-pass anchoring in mitigating representational
drift and improving the accuracy--compute trade-off
of non-uniform recurrence.
Further details are provided in
Appendix~\ref{app:reentry}.

\paragraph{Coda input.}
\begin{table}[!htb]
\centering
\caption{\textbf{Ablation of Coda input.} All variants use the \texttt{W4[1,4]} schedule with anchored re-entry on Qwen3-1.7B over four benchmarks. All variants execute $33$ layers per step. $\Delta$Tok is the change in mean output length relative to our method. The best and second-best results are bolded and underlined, respectively.}
\label{tab:coda-ablation}
\scriptsize
\setlength{\tabcolsep}{3.2pt}
\renewcommand{\arraystretch}{1.15}
\begin{tabular}{@{}lcccccc@{}}
\toprule
Coda Input & HotpotQA & EvalPlus & BBH & GSM8K & Avg. & $\Delta$Tok \\
\midrule
$d_3$ & 27.54 & \textbf{57.93} & 67.96 & \underline{88.67} & 60.53 & $-51.1$ \\
$\frac{y_1+d_3}{2}$ & 33.79 & \underline{56.09} & 70.56 & \textbf{89.06} & 62.37 & $-65.0$ \\
$y_3$ & \underline{41.80} & 53.32 & \underline{71.48} & 88.48 & \underline{63.77} & $+166.3$ \\
\rowcolor{taperblue} {\boldmath$\frac{y_1+y_3}{2}$} & \textbf{42.77} & 53.69 & \textbf{71.67} & 88.48 & \textbf{64.15} & $0.0$ \\
\bottomrule
\end{tabular}
\end{table}

We examine the effects of terminal damping and
averaging with the initial Core output.
The damped terminal state is defined as
$d_3=(1-\eta)h_{\ell_3}^{(3)}+\eta y_3$,
where $\eta=1/3$.
As shown in Table~\ref{tab:coda-ablation},
removing terminal damping improves average
accuracy both with and without averaging.
Our default achieves the highest
average accuracy of $64.15\%$.
Compared with using $y_3$
alone, it performs comparably
while reducing mean output length by $13.8\%$.

\paragraph{KV-cache policies.}
\begin{table}[!htb]
\centering
\caption{\textbf{Ablation of KV-cache policies.}
We compare four cache policies on Qwen3-1.7B and report their persistent BF16 cache storage per token
using the \texttt{W4[1,4]} schedule over four benchmarks.
All policies execute 33 layers per decoding step. The best and second-best results are bolded and underlined, respectively.}
\label{tab:kv-ablation}
\scriptsize
\setlength{\tabcolsep}{3.0pt}
\renewcommand{\arraystretch}{1.15}
\begin{tabular}{@{}lcccccc@{}}
\toprule
KV Policy & KV (KiB / tok) & HotpotQA & EvalPlus & BBH & GSM8K & Avg. \\
\midrule
\texttt{KV1-last} & $112$ ($+0.0\%$) & \textbf{45.31} & 52.21 & 70.00 & \underline{88.87} & 64.10 \\
\texttt{KV[1,2,2]} & $128$ ($+14.3\%$) & 40.82 & 53.32 & \textbf{72.59} & \textbf{89.45} & 64.05 \\
\texttt{KV[1,2,3]} & $132$ ($+17.9\%$) & \underline{44.14} & \textbf{53.87} & 70.93 & 87.89 & \textbf{64.21} \\
\rowcolor{taperblue}
\textbf{\texttt{KV1-first}} & \textbf{112 (+0.0\%)} & 42.77 & \underline{53.69} & \underline{71.67} & 88.48 & \underline{64.15} \\
\bottomrule
\end{tabular}
\end{table}

We compare four KV-cache policies under the
\texttt{W4[1,4]} schedule, focusing on which
KV states of previous tokens are reused during
recurrent computation.
Under all four policies, each Core layer recomputes
the keys and values of the current token.
\texttt{KV1-first} and \texttt{KV1-last} reuse
the KV states computed during the initial and
final iterations, respectively.
\texttt{KV[1,2,2]} shares a second cache slot
between the last two recurrent iterations, whereas
\texttt{KV[1,2,3]} maintains a separate cache
slot for each iteration.
As shown in Table~\ref{tab:kv-ablation},
retaining iteration-specific KV states increases
persistent KV cache storage by $14.3\%$--$17.9\%$
with little change in average accuracy.
The four policies differ by approximately $0.16$~pp
in average accuracy.
These results support initial-pass KV reuse,
which maintains competitive average accuracy
while preserving the backbone's KV-cache
storage of $112$\,KiB per token.

\begin{figure*}[t]
\centering
\includegraphics[width=\textwidth]{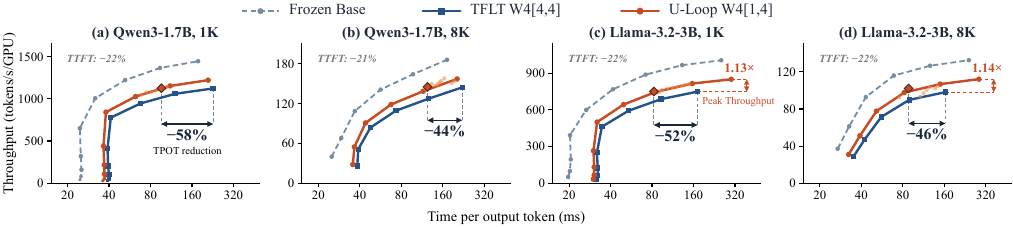}
\caption{\textbf{Throughput--latency trade-offs.}
Batched decoding on a single A800 at context
lengths of 1K and 8K tokens over 16 decoding steps.
Faint points show additional measurements.
Diamonds mark the smallest tested U-Loop batches
that reach or exceed TFLT's peak measured throughput.
Horizontal arrows show the corresponding
reductions in time per output token (TPOT),
and vertical arrows compare peak throughput.
TTFT reductions are measured relative to
TFLT at the largest shared batch size.
Details are in
Appendix~\ref{app:decode-timing}.}
\label{fig:decode-batch}
\end{figure*}

\paragraph{Prefill policies.}
\begin{table}[!htb]
\centering
\caption{\textbf{Ablation of prefill policies.}
We compare standard prefill (P1) and recurrent
prefill (P3) on Qwen3-1.7B using the
\texttt{W4[1,4]} schedule.
P1/P3 use 28/33 layer calls per prefix token
and 33 calls per decoding step.
TTFT denotes time to first token.
Each cell reports P1/P3.
Bold indicates the better result for each metric.}
\label{tab:prefill-ablation}
\scriptsize
\setlength{\tabcolsep}{3.5pt}
\renewcommand{\arraystretch}{1.15}
\begin{tabular}{@{}lccc@{}}
\toprule
Task & Accuracy (\%) & TTFT (ms) & TFLOPs / question \\
\midrule
HotpotQA & \textbf{42.77} / 39.65 & \textbf{810} / 993 & \textbf{6.945} / 7.513 \\
EvalPlus & 53.69 / \textbf{56.09} & \textbf{146} / 171 & \textbf{1.444} / 1.549 \\
BBH      & 71.67 / \textbf{72.41} & \textbf{76} / 87   & \textbf{8.425} / 9.797 \\
GSM8K    & \textbf{88.48} / 88.09 & \textbf{64} / 71   & 7.113 / \textbf{7.073} \\
\midrule
\rowcolor{taperblue} Avg. & \textbf{64.15} / 64.06 & \textbf{274} / 330 & \textbf{5.982} / 6.483 \\
\bottomrule
\end{tabular}
\end{table}

We investigate whether extending recurrence to
prompt tokens provides additional benefits.
As shown in Table~\ref{tab:prefill-ablation},
recurrent prefill increases time to first token by $20.6\%$ and computational cost per
question by $8.4\%$, with little change in
average accuracy.
In contrast, likelihood-based multiple-choice
evaluation relies primarily on prompt processing
without autoregressive token generation.
Applying standard
prefill would leave the prompt prefix
unrefined relative to TFLT and TAPS, which both use recurrent prefill.
We therefore use standard prefill for
generation and recurrent prefill for
likelihood-based evaluation. Details are given in Appendix~\ref{app:protocol}.

\paragraph{EARS selection metric and threshold.}

\begin{table}[!htb]
\centering
\caption{\textbf{Ablation of the EARS selection metric.}
Sel--Hold reports the mean Spearman rank correlation
over all 16 schedules per model.
Selected Acc.\ reports the mean accuracy (\%)
of the selected schedules across four generation
benchmarks and four models.
Top-1 agreement counts models with identical
top-ranked schedules across splits.
The best and second-best scores are in bold
and underlined, respectively.}
\label{tab:ears-metric}
\scriptsize
\setlength{\tabcolsep}{4pt}
\renewcommand{\arraystretch}{1.15}
\begin{tabular}{@{}lccc@{}}
\toprule
Selection metric &
Sel--Hold $\rho$ &
Selected Acc.\ (\%) &
Top-1 agreement \\
\midrule
Raw prob. gain          & 0.945 & \underline{60.21} & \underline{3/4} \\
Calibrated prob. gain   & 0.931 & 60.09 & \underline{3/4} \\
High-entropy prob. gain & 0.872 & 60.07 & 1/4 \\
Raw PPL                 & \underline{0.947} & 59.94 & 2/4 \\
Calibrated PPL          & \textbf{0.954} & 60.15 & \underline{3/4} \\
\rowcolor{taperblue}
\textbf{EARS}           & 0.945 & \textbf{60.53} & \textbf{4/4} \\
\bottomrule
\end{tabular}
\end{table}

For each model, we rank all 16 schedules using
158 selection trajectories and evaluate the
top-ranked schedule of each metric on four
generation benchmarks.
As shown in Table~\ref{tab:ears-metric},
EARS achieves the highest mean downstream
accuracy of $60.53\%$.
Removing high-entropy masking or temperature
calibration reduces mean accuracy to $60.09\%$
and $60.07\%$, respectively.
EARS is also the only metric to achieve $4/4$
cross-split top-1 agreement.
Increasing the entropy threshold from
$\tau{=}0.50$ to $0.75$ preserves the selected
schedule on all four models.
Further details are provided in
Appendix~\ref{app:ears-objective}.
\subsection{Inference Efficiency}
\label{sec:efficiency}

We estimate inference costs using actual response
lengths over 4,465 questions across six generation
benchmarks.
On Qwen3-1.7B, U-Loop requires $10.01$~TFLOPs
per question and reduces compute by $3.0\%$ and
$14.7\%$ relative to TFLT and TAPS, respectively.
As shown in Figure~\ref{fig:decode-batch},
U-Loop reaches or exceeds TFLT's peak
throughput at smaller batch sizes, reducing
time per output token (TPOT) by $44$--$58\%$
over 16 decoding steps.
At identical batch sizes, U-Loop reduces TPOT
by $8.18$--$8.26\%$ over 1,024 decoding steps
across all three 28-layer models.
U-Loop reduces time to first token (TTFT)
by $21$--$22\%$ relative to TFLT across
all four settings.
On 324 benchmark questions with Qwen3-1.7B,
U-Loop achieves $11.9\%$ and $9.2\%$ higher
token throughput than TFLT and TAPS.
While EGLR achieves the highest throughput,
U-Loop reduces TTFT by $41.6\%$ relative to EGLR
and achieves higher average scores in
Table~\ref{tab:main-baselines}.
Appendix~\ref{app:cost_voting} reports timing and memory measurements.
\endgroup

\section{Limitations}
\label{sec:discussion}

Our evaluation covers models with up to 4B parameters, and the gains on multiple-choice benchmarks vary across models and tasks. Using EARS with more recurrent iterations does not guarantee higher downstream accuracy. Although EARS produces consistent rankings across data splits within a given Core window, its scores are less reliable for comparing schedules across different Core placements. Jointly selecting the Core location, width, and recurrent schedule is still an open problem. We leave the sensitivity of EARS to the choice of teacher trajectories for future work.

\section{Conclusion}
\label{sec:conclusion}

We introduce U-Loop, a training-free recurrent architecture that varies the number of layers executed across iterations while preserving a common terminal layer. EARS selects recurrent schedules offline using calibrated probability gains at high-entropy positions. U-Loop achieves the highest average accuracy among the evaluated methods on each of four frozen models. On three models, EARS selects a contract-then-expand schedule that reduces additional recurrent layer calls by 37.5\% relative to full repetition. Our matched-budget experiments show that both the layers revisited and their execution order influence downstream performance, highlighting the importance of allocating computation across recurrent iterations.

\clearpage
\endgroup
\section*{AI Disclosure Statement}
Generative AI tools were used to assist with implementing inference and evaluation scripts, managing experimental runs, preparing figures, checking statistical calculations, and editing the manuscript. The authors reviewed the methodology, experimental evidence, and manuscript and take responsibility for the submitted work.

\section*{Impact Statement}
This work investigates how to allocate inference-time computation in pretrained language models. More efficient recurrent inference may reduce the computational cost of improving model performance. However, modifying the inference process may also affect model behavior, including the reliability of generated responses. Our experiments focus on benchmark accuracy and computational efficiency and do not establish the safety of recurrent inference in downstream applications.

\bibliography{references}
\bibliographystyle{icml2027}

\clearpage
\appendix
\onecolumn
\section{Experimental Setup and Statistical Analysis}
\label{app:protocol}

\paragraph{Models and Implementation.}
\begin{table}[htbp]
\caption{\textbf{Model configurations and default EARS schedules.}
EARS selects schedules at $K{=}3$ under an additional budget of
$B_{\max}=8$. For the three 28-layer models, EARS selects the \texttt{W4[1,4]} schedule, while for the 36-layer model, EARS selects the \texttt{W4[4,4]} schedule, demonstrating that EARS is not restricted to contract-then-expand schedules.
Layer indices are zero-based and inclusive.}
\label{tab:settings}
\centering
\footnotesize
\setlength{\tabcolsep}{8pt}
\begin{tabular}{@{}lrcc@{}}
\toprule
Model & $L$ & Core & Schedule \\
\midrule
Qwen3-0.6B & 28 & $[12,15]$ & \texttt{W4[1,4]} \\
Qwen3-1.7B & 28 & $[12,15]$ & \texttt{W4[1,4]} \\
Qwen3-4B & 36 & $[15,18]$ & \texttt{W4[4,4]} \\
Llama-3.2-3B & 28 & $[12,15]$ & \texttt{W4[1,4]} \\
\bottomrule
\end{tabular}
\end{table}

We evaluate four frozen language models in BF16
using PyTorch's scaled dot-product attention.
Table~\ref{tab:settings} summarizes the model
configurations, default Core windows, and
EARS-selected schedules.
All layer indices are zero-based and inclusive.
We use Llama-3.2-3B as shorthand for
Llama-3.2-3B-Instruct throughout the paper.
Within each controlled comparison, we use
the same batch size and input ordering across
methods or candidate schedules.

\paragraph{Hardware and Software.}
For timing experiments and controlled ablations
on NVIDIA A800 80\,GB GPUs, we use PyTorch 2.11.0,
CUDA 12.8, and Transformers 4.52.4.
Additional hardware details for the extended schedule sweeps
and ablation studies are in
Appendices~\ref{app:window} and~\ref{app:ablations}.

\subsection{Generation and Scoring}

\paragraph{Decoding Settings.}
For HotpotQA, BBH, GSM8K, and MATH-500, all runs
use native chat templates, a fixed random seed
of $20260928$, temperature $0.6$, and min-$p$
of $0$.
For Qwen3 models, we enable Thinking mode with
top-$p$ of $0.95$ and top-$k$ of $20$.
On HotpotQA, BBH, and GSM8K, the $32{,}768$-token
context limit includes both the prompt and response.
On MATH-500, we allow up to $32{,}768$ new tokens
for reasoning and the final answer, excluding
the prompt.
For Llama-3.2-3B, we use top-$p$ of $0.9$ and
top-$k$ of $50$, allowing up to $512$ new
tokens on HotpotQA, BBH, and GSM8K and
$5{,}120$ new tokens on MATH-500.
HumanEval+ and MBPP+ extend HumanEval
\citep{chen2021evaluating} and MBPP
\citep{austin2021program} with additional
tests from EvalPlus \citep{liu2023evalplus}.
For coding tasks, all models use
greedy decoding with Thinking disabled and
a maximum of $1{,}024$ new tokens.

\paragraph{Evaluation Sets and Metrics.}
We use two evaluation sets for the main
comparisons and schedule analyses. We compute all averages and pairwise differences
from unrounded scores and round only the final
reported values. The main evaluation and ablations
use independently generated responses.
Differences in hardware and batches
may lead to small variations.

\begin{itemize}
  \item \textbf{Nine-benchmark evaluation.}
  Table~\ref{tab:main-baselines} reports
  normalized exact match on $1{,}024$ HotpotQA
  distractor questions, comprising $818$ bridge
  and $206$ comparison questions disjoint from
  the $128$ development questions.
  We select 40 questions from each subtask in BBH and evaluate $1{,}080$ questions in total, reporting final-answer accuracy. We report accuracy on all $1{,}319$ GSM8K
  test questions, evaluate all MATH-500 questions using
  \texttt{math-verify} 0.9.0, and report
  pass@1 separately for 164 HumanEval+
  problems and 378 MBPP+ problems.
  MMLU, GPQA Main, and ARC-Challenge use their full test sets of $14{,}042$, $448$, and $1{,}172$ problems, respectively.

  \item \textbf{Four-task evaluation.}
  We evaluate recurrent schedules on
  subsets of $512$ HotpotQA, $540$ BBH, and
  $512$ GSM8K problems, with $20$ problems per
  BBH subtask, together with $542$ EvalPlus
  problems that pool HumanEval+ and MBPP+ into
  a single pass@1 score.
  We assign equal weight to each of the four
  tasks when computing the average score.
\end{itemize}

\subsection{Likelihood-Based Evaluation}

\paragraph{Prompting and Scoring.}
For MMLU and GPQA Main, we use zero-shot
prompts and score the conditional log-likelihood
of answer letters and parenthesized answer
labels, respectively.
For ARC-Challenge, we use 25-shot prompts
and score full answer continuations, normalizing
their log-likelihood by the character length
of each answer choice.

\paragraph{Prefill Policy.}
Likelihood-based evaluation primarily relies on
prompt processing without free-form generation.
Standard prefill would bypass recurrent refinement
for most input tokens, creating a computational
mismatch with TFLT and TAPS, which use recurrent
prefill.
We therefore apply recurrent prefill to U-Loop
on all likelihood-based benchmarks.

\subsection{Paired Comparisons and Confidence Intervals}

\paragraph{Paired Accuracy Differences.}
For each benchmark $t$ with $n_t$ paired
responses, let $g_t$ denote the number of
problems answered correctly only by the first
method and $l_t$ denote the number answered
correctly only by the second, representing
gains and losses of the first method over the
second, respectively.
Across $T$ benchmarks, the unweighted
macro-average accuracy difference in
percentage points is
\begin{equation}
  \widehat{\Delta}
  = \frac{100}{T}
    \sum_{t=1}^{T}\frac{g_t-l_t}{n_t}.
  \label{eq:macro}
\end{equation}

\paragraph{Bootstrap Confidence Intervals.}
We use paired bootstrap resampling
\citep{koehn2004statistical} to estimate
the uncertainty of accuracy differences
in Table~\ref{tab:main-baselines}.
The corresponding confidence intervals are in Appendix Table~\ref{tab:ears-expanded-pairs}.
Within each benchmark, we sample $n_t$
questions with replacement and recompute
the accuracy of each method using its
predictions on the same sampled questions.
We repeat this procedure $10{,}000$ times
using a PCG64 random number generator with
seed $20261214$.

To account for multiple comparisons, we
construct simultaneous 95\% confidence
intervals following the bootstrap sup-$t$
procedure of \citet{montiel2019simultaneous}.
For each model and aggregate metric, let
$\mathcal{I}_{\mathrm{cmp}}$ index the four
comparisons between U-Loop and Frozen Base,
TFLT, TAPS, and EGLR.

For each $j\in\mathcal{I}_{\mathrm{cmp}}$, let
$\widehat{\Delta}_j$ denote the observed
accuracy difference,
$\widehat{\Delta}_{j,r}^{*}$ its estimate
in bootstrap replicate $r$, and
$\widehat{\mathrm{SE}}_j$ the standard
deviation of its bootstrap estimates.
For each replicate, we compute the maximum
absolute standardized deviation
\begin{equation}
  M_r =
  \max_{j\in\mathcal{I}_{\mathrm{cmp}}}
  \frac{
    \left|\widehat{\Delta}_{j,r}^{*}
    -\widehat{\Delta}_j\right|
  }{
    \widehat{\mathrm{SE}}_j
  }.
  \label{eq:bootstrap-max}
\end{equation}

We take the 95th percentile of the
$10{,}000$ values of $M_r$ as the critical
value $c_{0.95}$.
The simultaneous confidence interval is
\begin{equation}
  \widehat{\Delta}_j
  \pm c_{0.95}\,\widehat{\mathrm{SE}}_j.
  \label{eq:bootstrap-ci}
\end{equation}

Sensitivity analyses and ablation studies
in Appendices~\ref{app:window} and~\ref{app:ablations}
use pointwise 95\% confidence intervals.
We obtain these intervals from the 2.5th
and 97.5th percentiles of $10{,}000$ paired
bootstrap estimates using the same random seed.
Accuracy confidence intervals quantify sampling
uncertainty across evaluation examples
conditional on the observed predictions.
Variability across decoding seeds is outside
the scope of this analysis.

\FloatBarrier
\section{Implementation Details and Baseline Configurations}
\label{app:implementation}

\subsection{U-Loop Decoding Algorithm}

\begin{algorithm}[hbtp]
\caption{U-Loop decoding at position $t$}
\label{alg:token}
\begin{algorithmic}[1]
\REQUIRE Token $x_t$, cache $\mathcal{C}_{<t}$, Core $[a,b]$,
         and schedule $\pi=(w_2,\ldots,w_K)$
\STATE Set $\eta\gets 1/K$ and $\ell_r\gets b-w_r+1$ for $r=2,\ldots,K$
\STATE Run the Prelude and full Core once, saving the input
       $h_{\ell_r}^{(1)}$ at each distinct entry layer and the Core output $y_1$
\STATE Append the initial-pass KV for the Prelude and Core to the cache
\FOR{$r=2$ \textbf{to} $K$}
  \STATE $h\gets (1-\eta)h_{\ell_r}^{(1)}+\eta y_{r-1}$
  \FOR{$\ell=\ell_r$ \textbf{to} $b$}
    \STATE $h\gets T_\ell(h\mid\mathcal{C}_{\ell,<t})$
           using the current token's recomputed query, key, and value
    \STATE Restore the initial-pass KV 
           $(k_{\ell,t}^{(1)},v_{\ell,t}^{(1)})$ at position $t$
  \ENDFOR
  \STATE $y_r\gets h$
\ENDFOR
\STATE Run the Coda once on $\tfrac{1}{2}(y_1+y_K)$ and append its KV
\STATE \textbf{return} next-token logits from the LM head and cache $\mathcal{C}_{\leq t}$
\end{algorithmic}
\end{algorithm}

Under standard prefill, U-Loop processes the first $P-1$
prompt tokens once. Algorithm~\ref{alg:token} applies to the final
prompt token and each subsequent decoding step.
At layer $\ell$, $T_\ell(h\mid\mathcal{C}_{\ell,<t})$ uses the
initial-pass keys and values of previous tokens and recomputes
the query, key, and value at position $t$.
Only the initial-pass keys and values are retained.

\subsection{Training-Free Baselines}

\paragraph{Fixed-width recurrence.}
We use the anchored Runge--Kutta variant of
TFLT~\citep{chen2026tflt} with anchor weight $\beta=0.5$
and the P/S-Sign controller of TAPS~\citep{wang2026taps}.
Both methods use \texttt{W4[4,4]} on the four-layer
Core $[a,b]$ with $K=3$ iterations during prefill
and decoding, requiring $L+2W$ layer calls per decoding step.
For iteration $r$, let $y_r=g_{a:b}(h_a^{(r)})$ and
$\delta_r=y_r-h_a^{(r)}$.
Both methods perform damped Euler updates
with rolling re-entry and step size
$\eta_r=\gamma_r/K$,
\begin{equation}
  h_a^{(r+1)}=h_a^{(r)}+\frac{\gamma_r}{K}\delta_r,
  \quad \text{for } r<K.
  \label{eq:baseline-damped-state}
\end{equation}
TFLT fixes $\gamma_r=1$ throughout.
TAPS initializes $\gamma_1=1$ and adaptively adjusts
the step size for $r=2,\ldots,K$ according to
\begin{equation}
  \gamma_r=\operatorname{clip}_{[0.8,\,1.2]}\!\left(
  1+0.275\,\operatorname{sign}\!\left[
  \|\delta_r+\delta_{r-1}\|_F^2
  -1.5\|\delta_r-\delta_{r-1}\|_F^2
  \right]\right).
  \label{eq:baseline-taps}
\end{equation}
The final damped state is
$d_K=h_a^{(K)}+\frac{\gamma_K}{K}\delta_K$.
As summarized in Table~\ref{tab:method_compare},
TFLT averages $y_1$ and $d_K$ as the Coda input,
while TAPS uses $d_K$ directly.
U-Loop averages the raw Core outputs
$y_1$ and $y_K$ as in Eq.~\ref{eq:readout}.

\begin{table}[htbp]
\centering
\caption{\textbf{Recurrent configurations for the main
generation benchmarks.}
Iterations include the initial forward pass and all
subsequent recurrent passes.
EGLR revisits the final four decoder layers, so its
output goes directly to the LM head.}
\label{tab:method_compare}
\footnotesize
\setlength{\tabcolsep}{6pt}
\renewcommand{\arraystretch}{1.12}
\begin{tabular}{@{}lcccccc@{}}
\toprule
Method & Layer span & Iterations & Re-entry
& Mixing weight & Coda input & Prefill \\
\midrule
TFLT & $[a,b]$ & 3 & Rolling
& $1/K$ & $\tfrac{1}{2}(y_1+d_K)$ & Recurrent \\
TAPS & $[a,b]$ & 3 & Rolling
& $\gamma_r/K$ & $d_K$ & Recurrent \\
EGLR & Final four & 1--4 & Fixed anchor
& $0.2$ & -- & Standard \\
\textbf{U-Loop} & $[\ell_r,b]$ & 3 & Depth-specific anchor
& $1/K$ & $\tfrac{1}{2}(y_1+y_K)$ & Standard \\
\bottomrule
\end{tabular}
\end{table}

\paragraph{Entropy-gated recurrence.}
For EGLR~\citep{bhattacharjee2026eglr}, we use a single
rollout without voting.
After standard prefill, EGLR revisits the final four
decoder layers up to three times when the next-token
entropy exceeds $\tau_{\mathrm{gate}}$.
Each iteration assigns weight $0.8$ to the initial
block input and $0.2$ to the norm-matched output
of the previous iteration.
Additional iterations stop early when the KL divergence
between successive next-token distributions falls
below $5\times10^{-4}$.
The persistent KV cache retains the initial-pass
keys and values.

\subsection{EGLR Threshold Calibration}
\label{app:eglr-cal}

\begin{table}[htbp]
\centering
\caption{\textbf{EGLR thresholds and trigger rates.}
$n$ is the calibration set size. Thresholds are in nats.
Rate is the percentage of generated tokens that trigger at least
one additional iteration. Dashes indicate likelihood-based evaluation
without free generation.}
\label{tab:eglr-drift}
\footnotesize
\begin{tabular*}{\linewidth}{@{\extracolsep{\fill}}lr*{4}{rr}@{}}
\toprule
& & \multicolumn{2}{c}{Qwen3-0.6B}
  & \multicolumn{2}{c}{Qwen3-1.7B}
  & \multicolumn{2}{c}{Qwen3-4B}
  & \multicolumn{2}{c}{Llama-3.2-3B} \\
\cmidrule(lr){3-4}\cmidrule(lr){5-6}\cmidrule(lr){7-8}\cmidrule(l){9-10}
Benchmark & $n$
& $\tau_{\mathrm{gate}}$ & Rate & $\tau_{\mathrm{gate}}$ & Rate
& $\tau_{\mathrm{gate}}$ & Rate & $\tau_{\mathrm{gate}}$ & Rate \\
\midrule
HotpotQA   & 128 & 1.519 & 8.74 & 0.947 & 5.65 & 1.007 & 5.44 & 1.463 & 7.23 \\
BBH        &  64 & 1.588 & 9.18 & 1.199 & 5.49 & 1.309 & 5.73 & 1.944 & 5.76 \\
HumanEval+ &  49 & 1.252 & 2.79 & 0.899 & 3.35 & 0.663 & 1.71 & 0.923 & 3.26 \\
MBPP+      &  49 & 1.252 & 5.21 & 0.899 & 4.73 & 0.663 & 2.94 & 0.923 & 4.25 \\
GSM8K      &  64 & 1.604 & 6.16 & 0.956 & 8.71 & 1.022 & 7.71 & 1.199 & 6.02 \\
MATH-500   &  64 & 1.500 & 6.81 & 1.155 & 5.25 & 1.172 & 5.42 & 1.069 & 6.28 \\
\midrule
MMLU       &  64 & 2.260 &   -- & 1.471 &   -- & 1.350 &   -- & 1.435 &   -- \\
GPQA Main  &  64 & 2.500 &   -- & 1.346 &   -- & 1.830 &   -- & 2.094 &   -- \\
ARC-C      &  64 & 2.500 &   -- & 2.500 &   -- & 2.500 &   -- & 2.500 &   -- \\
\bottomrule
\end{tabular*}
\end{table}

\paragraph{Threshold calibration.}
Following \citet{bhattacharjee2026eglr}, we set
$\tau_{\mathrm{gate}}=\min\{2.5,Q_{0.95}(H)\}$
nats for each model and benchmark, where
$Q_{0.95}(H)$ denotes the 95th percentile of
token-level predictive entropy obtained by greedy
decoding without additional recurrence.
Table~\ref{tab:eglr-drift} reports the calibrated
thresholds and trigger rates for each benchmark.

\paragraph{Calibration data.}
We construct calibration sets from HotpotQA, BBH,
GSM8K, MATH, MMLU, GPQA Extended, and ARC-Challenge.
HumanEval+ and MBPP+ share a calibration set
drawn from the MBPP validation split.
All calibration examples are disjoint from
the corresponding evaluation sets.
Table~\ref{tab:eglr-drift} reports the
set sizes for each benchmark.

\FloatBarrier
\section{Additional Results and EARS Analysis}
\label{app:full-results}

\subsection{Additional Benchmark Results}
\label{app:ears-evaluation}

\paragraph{Paired comparisons.}
Table~\ref{tab:ears-expanded-pairs} compares
U-Loop with each baseline in Table~\ref{tab:main-baselines}
using the paired bootstrap procedure in Appendix~\ref{app:protocol}.
We average scores equally across the six generation
benchmarks and, separately, across all nine benchmarks.
U-Loop achieves a higher nine-benchmark mean than
each baseline on all four models.
The simultaneous 95\% intervals exclude zero
for two of the 16 overall comparisons, both
against TAPS on Qwen3-0.6B and Llama-3.2-3B.

\begin{table}[htbp]
\centering
\caption{\textbf{Paired accuracy differences in percentage points.}
Each estimate gives the U-Loop score minus the baseline score.
Brackets show simultaneous 95\% confidence intervals following Appendix~\ref{app:protocol}.
\textbf{Bold} indicates intervals excluding zero.}
\label{tab:ears-expanded-pairs}
\footnotesize
\setlength{\tabcolsep}{6pt}
\renewcommand{\arraystretch}{1.09}
\begin{tabular}{@{}llrr@{}}
\toprule
Model & Baseline & $\Delta$ Generation mean & $\Delta$ Overall mean \\
\midrule
Qwen3-0.6B & Frozen Base & $+0.29\,[-1.36,1.95]$ & $+0.23\,[-0.96,1.42]$ \\
 & TFLT & $+1.23\,[-0.36,2.82]$ & $+0.99\,[-0.13,2.12]$ \\
 & TAPS & $\boldsymbol{+2.86\,[1.23,4.49]}$ & $\boldsymbol{+2.02\,[0.84,3.20]}$ \\
 & EGLR & $+0.42\,[-1.38,2.21]$ & $+0.45\,[-0.83,1.73]$ \\
\midrule
Qwen3-1.7B & Frozen Base & $+0.77\,[-0.83,2.37]$ & $+0.58\,[-0.55,1.71]$ \\
 & TFLT & $+0.28\,[-1.40,1.96]$ & $+0.13\,[-1.02,1.29]$ \\
 & TAPS & $+1.08\,[-0.55,2.71]$ & $+0.90\,[-0.25,2.06]$ \\
 & EGLR & $+0.71\,[-1.06,2.48]$ & $+0.56\,[-0.68,1.80]$ \\
\midrule
Qwen3-4B & Frozen Base & $+0.31\,[-0.79,1.40]$ & $+0.31\,[-0.51,1.12]$ \\
 & TFLT & $+0.64\,[-0.72,2.01]$ & $+0.34\,[-0.60,1.28]$ \\
 & TAPS & $+0.95\,[-0.42,2.33]$ & $+0.30\,[-0.67,1.28]$ \\
 & EGLR & $+0.48\,[-0.71,1.68]$ & $+0.44\,[-0.43,1.30]$ \\
\midrule
Llama-3.2-3B & Frozen Base & $+1.57\,[-0.06,3.20]$ & $+0.88\,[-0.23,2.00]$ \\
 & TFLT & $+1.34\,[-0.21,2.88]$ & $+0.72\,[-0.34,1.78]$ \\
 & TAPS & $\boldsymbol{+2.30\,[0.67,3.94]}$ & $\boldsymbol{+1.56\,[0.42,2.69]}$ \\
 & EGLR & $\boldsymbol{+1.69\,[0.003,3.38]}$ & $+0.97\,[-0.19,2.14]$ \\
\bottomrule
\end{tabular}
\end{table}

\subsection{EARS Selection and Sensitivity Analysis}
\label{app:ears-objective}

\paragraph{Calibration and scoring.}
We use 356 reasoning trajectories generated by
Qwen3-235B from AM-Qwen3-Distilled, each
corresponding to a distinct question.
We allocate 40 trajectories to temperature
calibration, 158 to schedule selection, and
158 to held-out evaluation, using identical
splits across all four models.
For each model, we fit a separate temperature
for the frozen backbone and each candidate
schedule using all calibration target tokens.
If fewer than eight positions in a trajectory
meet the entropy threshold, we retain the eight
highest-entropy positions.
We average probability gains within each
trajectory and then equally across trajectories.

\paragraph{Selection metrics and evaluation.}
We compare four probability-gain metrics by
independently varying temperature calibration
and entropy masking.
We also evaluate raw and calibrated perplexity
by pooling token losses across trajectories.
For each model, we independently rank all 16
schedules on the selection and held-out splits.
We evaluate each metric's selection winner on
HotpotQA, pooled EvalPlus, BBH, and GSM8K,
weighting the four tasks equally.
Table~\ref{tab:ears-obj-4m} reports per-model
results underlying Table~\ref{tab:ears-metric}.
Across the four models, EARS achieves the
highest mean selected accuracy of $60.53\%$,
falling $0.44$~pp short of the best measured
schedules on average.

\paragraph{Entropy threshold sensitivity.}
We vary $\tau$ from $0$ to $1.00$ nats,
reusing the same temperatures fitted on all
calibration tokens for each model and schedule.
At $\tau=0$, all target positions contribute
to schedule scoring.
As shown in Table~\ref{tab:ears-entropy-threshold},
the default threshold of $0.50$ achieves the
highest mean cross-split rank correlation.
Increasing $\tau$ to $0.75$ reduces the number
of selected positions by $23.55\%$ while
preserving the selected schedule on all four
models.
Neither threshold triggers the fallback rule
on either split.
At $\tau=1.00$, mean rank correlation falls
to $0.831$ and top-1 agreement to two of
four models.

\begin{table}[htbp]
\centering
\caption{\textbf{Cross-split consistency and downstream
accuracy of schedule selection.}
$\rho_{S,H}$ measures Spearman correlation over
all 16 schedules per model.
Selected Acc.\ reports the four-task mean accuracy
of the selection winner.
Gap measures its shortfall from the best measured
schedule in percentage points.
We evaluate schedules on the four
models, covering every metric's
selection winner.}
\label{tab:ears-obj-4m}
\footnotesize
\setlength{\tabcolsep}{3.8pt}
\begin{tabular}{@{}llccccc@{}}
\toprule
Model & Selection metric & $\rho_{S,H}$
& Selection top-1 & Held-out top-1
& Selected Acc.\ (\%) & Gap (pp) \\
\midrule
Qwen3-0.6B
& Raw prob. gain & 0.924
& \texttt{W4[4,1]} & \texttt{W4[4,1]}
& 48.49 & 1.77 \\
& Calibrated prob. gain & 0.765
& \texttt{W4[1,3]} & \texttt{W4[1,4]}
& 48.76 & 1.50 \\
& High-entropy prob. gain & 0.812
& \texttt{W4[3,4]} & \texttt{W4[2,4]}
& 49.06 & 1.20 \\
& Raw PPL & 0.879
& \texttt{W4[4,1]} & \texttt{W4[1,4]}
& 48.49 & 1.77 \\
& Calibrated PPL & 0.912
& \texttt{W4[4,1]} & \texttt{W4[4,1]}
& 48.49 & 1.77 \\
\rowcolor{taperblue}
& EARS & 0.838
& \texttt{W4[1,4]} & \texttt{W4[1,4]}
& \textbf{50.26} & \textbf{0.00} \\
\midrule
Qwen3-1.7B
& Raw prob. gain & 0.941
& \texttt{W4[4,1]} & \texttt{W4[4,1]}
& 63.93 & 0.23 \\
& Calibrated prob. gain & 0.974
& \texttt{W4[4,1]} & \texttt{W4[4,1]}
& 63.93 & 0.23 \\
& High-entropy prob. gain & 0.774
& \texttt{W4[4,1]} & \texttt{W4[1,4]}
& 63.93 & 0.23 \\
& Raw PPL & 0.976
& \texttt{W4[1,3]} & \texttt{W4[1,3]}
& 63.12 & 1.04 \\
& Calibrated PPL & 0.947
& \texttt{W4[4,1]} & \texttt{W4[4,1]}
& 63.93 & 0.23 \\
\rowcolor{taperblue}
& EARS & 0.968
& \texttt{W4[1,4]} & \texttt{W4[1,4]}
& \textbf{64.15} & \textbf{0.00} \\
\midrule
Qwen3-4B
& Raw prob. gain & 0.941
& \texttt{W4[2,4]} & \texttt{W4[3,4]}
& 75.60 & 0.30 \\
& Calibrated prob. gain & 0.988
& \texttt{W4[4,4]} & \texttt{W4[4,4]}
& 75.43 & 0.48 \\
& High-entropy prob. gain & 0.932
& \texttt{W4[4,4]} & \texttt{W4[3,4]}
& 75.43 & 0.48 \\
& Raw PPL & 0.947
& \texttt{W4[1,4]} & \texttt{W4[3,4]}
& \textbf{75.90} & \textbf{0.00} \\
& Calibrated PPL & 0.965
& \texttt{W4[1,4]} & \texttt{W4[3,4]}
& \textbf{75.90} & \textbf{0.00} \\
\rowcolor{taperblue}
& EARS & 0.976
& \texttt{W4[4,4]} & \texttt{W4[4,4]}
& 75.43 & 0.48 \\
\midrule
Llama-3.2-3B
& Raw prob. gain & 0.974
& \texttt{W4[4,2]} & \texttt{W4[4,2]}
& \textbf{52.82} & \textbf{0.72} \\
& Calibrated prob. gain & 0.997
& \texttt{W4[1,4]} & \texttt{W4[1,4]}
& 52.27 & 1.27 \\
& High-entropy prob. gain & 0.971
& \texttt{W4[1,2]} & \texttt{W4[1,2]}
& 51.87 & 1.67 \\
& Raw PPL & 0.985
& \texttt{W4[1,4]} & \texttt{W4[1,4]}
& 52.27 & 1.27 \\
& Calibrated PPL & 0.991
& \texttt{W4[1,4]} & \texttt{W4[1,4]}
& 52.27 & 1.27 \\
\rowcolor{taperblue}
& EARS & 0.997
& \texttt{W4[1,4]} & \texttt{W4[1,4]}
& 52.27 & 1.27 \\
\bottomrule
\end{tabular}
\end{table}

\begin{table}[htbp]
\centering
\caption{\textbf{Sensitivity of EARS to the entropy threshold.}
We report the mean cross-split Spearman correlation
and the number of models whose top-ranked schedules
agree across splits.
Each pair $[w_2,w_3]$ denotes the selection winner.
Shading marks the default threshold.}
\label{tab:ears-entropy-threshold}
\footnotesize
\setlength{\tabcolsep}{5pt}
\begin{tabular}{@{}ccccccc@{}}
\toprule
$\tau$ (nats) & $\rho_{S,H}$ & Top-1 agreement
& Qwen3-0.6B & Qwen3-1.7B & Qwen3-4B & Llama-3.2-3B \\
\midrule
0.00 & 0.931 & 3/4
& $[1,3]$ & $[4,1]$ & $[4,4]$ & $[1,4]$ \\
0.25 & 0.904 & 4/4
& $[1,4]$ & $[4,1]$ & $[4,4]$ & $[1,4]$ \\
\rowcolor{taperblue}
0.50 & 0.945 & 4/4
& $[1,4]$ & $[1,4]$ & $[4,4]$ & $[1,4]$ \\
0.75 & 0.860 & 4/4
& $[1,4]$ & $[1,4]$ & $[4,4]$ & $[1,4]$ \\
1.00 & 0.831 & 2/4
& $[1,4]$ & $[4,1]$ & $[4,4]$ & $[4,4]$ \\
\bottomrule
\end{tabular}
\end{table}
\FloatBarrier
\section{Generalization of Recurrent Scheduling}
\label{app:window}

We evaluate Qwen3-1.7B using the same EARS
calibration, selection, and held-out trajectories
described in Appendix~\ref{app:ears-objective}.
We report the unweighted mean accuracy across
HotpotQA, EvalPlus, BBH, and GSM8K, with
pointwise 95\% paired bootstrap confidence
intervals based on 10,000 resamples within
each benchmark.

\subsection{Deeper Recurrence}
\label{app:k4}

\paragraph{Schedule ranking.}
For the four-layer Core at $[12,15]$, increasing the iteration count
$K$ from 3 to 4 expands the search space from
16 to 64 schedules.
Each schedule $\pi=(w_2,w_3,w_4)$ requires
$B(\pi)=w_2+w_3+w_4$ additional layer calls,
yielding ten possible budgets from 3 to 12.
With $\eta=1/4$, EARS achieves a cross-split
Spearman correlation of $\rho=0.946$ across
all 64 schedules.
Table~\ref{tab:k4-budget} summarizes the
candidate schedules and EARS selections
at each budget.
Among the eight budgets admitting multiple
candidates, the selection and held-out splits
agree on the top-ranked schedule in five cases.
In the remaining three, the two highest-ranked
schedules exchange positions.

\begin{table}[htbp]
\centering
\caption{\textbf{EARS schedule selection under different
recurrent budgets at $K=4$.}
Layer calls denote the total number of decoder layer
evaluations per step.
The last two columns report the highest-ranked
schedule on the selection and held-out splits for each budget.
The shaded row indicates the budget used for
subsequent exhaustive downstream evaluation.}
\label{tab:k4-budget}
\footnotesize
\setlength{\tabcolsep}{8pt}
\renewcommand{\arraystretch}{1.10}
\begin{tabular}{@{}ccccc@{}}
\toprule
Budget $B$ & Layer calls & Total schedules
& Selection top-1 & Held-out top-1 \\
\midrule
3  & 31 & 1  & \texttt{W4[1,1,1]} & \texttt{W4[1,1,1]} \\
4  & 32 & 3  & \texttt{W4[1,2,1]} & \texttt{W4[1,2,1]} \\
5  & 33 & 6  & \texttt{W4[1,1,3]} & \texttt{W4[1,3,1]} \\
6  & 34 & 10 & \texttt{W4[1,1,4]} & \texttt{W4[1,1,4]} \\
7  & 35 & 12 & \texttt{W4[2,1,4]} & \texttt{W4[2,1,4]} \\
8  & 36 & 12 & \texttt{W4[3,1,4]} & \texttt{W4[3,1,4]} \\
\rowcolor{taperblue}
9  & 37 & 10 & \texttt{W4[4,1,4]} & \texttt{W4[4,1,4]} \\
10 & 38 & 6  & \texttt{W4[3,3,4]} & \texttt{W4[4,2,4]} \\
11 & 39 & 3  & \texttt{W4[4,3,4]} & \texttt{W4[3,4,4]} \\
12 & 40 & 1  & \texttt{W4[4,4,4]} & \texttt{W4[4,4,4]} \\
\bottomrule
\end{tabular}
\end{table}

\paragraph{Fixed-budget evaluation.}
At $B(\pi)=9$, the candidate set includes uniform
repetition \texttt{W4[3,3,3]} and nine
non-uniform schedules, each requiring 37 layer
calls per decoding step.
We evaluate all ten schedules on the four tasks as described in Appendix~\ref{app:protocol} using A800 GPUs.
The selection and held-out rankings correlate
at $\rho=0.915$, and each correlates with
the downstream ranking at $\rho=0.612$.
As shown in Figure~\ref{fig:k4-schedule}a
and Table~\ref{tab:k4-b9-full}, EARS identifies
the two best-performing schedules in the correct
order on the selection split.
The selected schedule \texttt{W4[4,1,4]}
achieves a mean accuracy of $64.63\%$,
outperforming uniform repetition by
$+2.24$~pp with a 95\% confidence interval
of $[0.91,3.57]$.

\begin{table}[htbp]
\centering
\caption{\textbf{Exhaustive schedule evaluation
at $K=4$ and $B=9$ on Qwen3-1.7B (\%).}
S and H denote EARS ranks on the selection
and held-out splits, respectively.
$\Delta$ reports the mean accuracy advantage
of the shaded schedule over each schedule in
percentage points with pointwise 95\% paired
bootstrap confidence intervals (CIs).
Bold marks the highest accuracy in each
column and intervals excluding zero.}
\label{tab:k4-b9-full}
\footnotesize
\setlength{\tabcolsep}{4.3pt}
\renewcommand{\arraystretch}{1.10}
\begin{tabular}{@{}rrlrrrrrr@{}}
\toprule
S & H & Schedule & HotpotQA & EvalPlus
& BBH & GSM8K & Avg. & $\Delta$ [95\% CI] \\
\midrule
\rowcolor{taperblue}
1 & 1 & \textbf{\texttt{W4[4,1,4]}}
& \textbf{41.21} & \textbf{56.09}
& 73.15 & 88.09 & \textbf{64.63} & --- \\
2 & 3 & \texttt{W4[3,2,4]}
& 39.06 & 55.90 & 72.41 & 88.48 & 63.96
& $+0.67\,[-0.52,1.92]$ \\
3 & 4 & \texttt{W4[2,3,4]}
& 38.87 & 54.24 & 69.81 & \textbf{89.26} & 63.05
& $\boldsymbol{+1.59\,[0.37,2.79]}$ \\
4 & 2 & \texttt{W4[1,4,4]}
& 41.02 & 54.61 & 71.85 & 87.30 & 63.70
& $+0.94\,[-0.25,2.12]$ \\
5 & 6 & \texttt{W4[2,4,3]}
& 39.26 & 53.87 & 71.48 & 88.67 & 63.32
& $+1.31\,[-0.04,2.67]$ \\
6 & 5 & \texttt{W4[4,4,1]}
& 37.30 & 55.35 & 71.30 & 88.67 & 63.16
& $\boldsymbol{+1.48\,[0.14,2.87]}$ \\
7 & 7 & \texttt{W4[3,4,2]}
& 37.11 & 53.69 & 70.56 & 88.28 & 62.41
& $\boldsymbol{+2.22\,[0.84,3.63]}$ \\
8 & 9 & \texttt{W4[4,3,2]}
& 38.87 & 54.24 & \textbf{73.52} & 88.48 & 63.78
& $+0.86\,[-0.46,2.17]$ \\
9 & 10 & \texttt{W4[3,3,3]}
& 36.13 & 55.35 & 70.00 & 88.09 & 62.39
& $\boldsymbol{+2.24\,[0.91,3.57]}$ \\
10 & 8 & \texttt{W4[4,2,3]}
& 39.45 & 53.51 & 70.37 & 89.06 & 63.10
& $\boldsymbol{+1.54\,[0.10,2.95]}$ \\
\bottomrule
\end{tabular}
\end{table}

\paragraph{Effect of execution order.}
To isolate the effect of execution order under a fixed budget,
we compare \texttt{W4[4,1,4]} with its two variants.
After the initial pass, all three schedules
revisit layers 12--14 twice and
layer 15 three times.
\texttt{W4[4,1,4]}
yields the highest mean accuracy of $64.63\%$,
compared with $63.70\%$ for \texttt{W4[1,4,4]}
and $63.16\%$ for \texttt{W4[4,4,1]}.
While only the latter comparison has a pointwise
95\% confidence interval excluding zero, these results suggest that execution order
can influence downstream performance even
when extra layer calls are identical.

\subsection{Varying Core Placement}
\label{sec:ears-window-transfer}

\paragraph{Offline rankings.}
We rank all 16 schedules at $K=3$ across five windows with the four-layer Core.
As shown in Table~\ref{tab:window-sweep}, cross-split correlations range from $0.709$ to $0.968$. The splits agree on the top schedule
in three windows.
\begin{table}[htbp]
\centering
\caption{\textbf{EARS rankings across five
four-layer Core windows.}
$\rho$ denotes the Spearman rank correlation
between the selection and held-out splits
over all 16 candidate schedules within each
window.}
\label{tab:window-sweep}
\footnotesize
\setlength{\tabcolsep}{7pt}
\renewcommand{\arraystretch}{1.10}
\begin{tabular}{@{}cccc@{}}
\toprule
Core $[a,b]$ & Selection top-3
& Held-out top-1 & $\rho$ \\
\midrule
$[10,13]$ & \texttt{W4[3,4]}, \texttt{W4[4,4]},
\texttt{W4[2,4]} & \texttt{W4[3,4]} & 0.965 \\
$[11,14]$ & \texttt{W4[4,4]}, \texttt{W4[2,4]},
\texttt{W4[1,4]} & \texttt{W4[1,4]} & 0.950 \\
$[12,15]$ & \texttt{W4[1,4]}, \texttt{W4[4,1]},
\texttt{W4[2,4]} & \texttt{W4[1,4]} & 0.968 \\
$[13,16]$ & \texttt{W4[1,3]}, \texttt{W4[2,3]},
\texttt{W4[4,1]} & \texttt{W4[1,4]} & 0.709 \\
$[14,17]$ & \texttt{W4[4,2]}, \texttt{W4[2,2]},
\texttt{W4[3,2]} & \texttt{W4[4,2]} & 0.759 \\
\bottomrule
\end{tabular}
\end{table}

\paragraph{Downstream comparisons.}
We compare the EARS choice with full repetition, using the runner-up
at $[11,14]$ where full repetition ranks first. Both panels of
Figure~\ref{fig:k4-schedule} use the same examples on A800 GPUs.
The selected schedule achieves higher mean accuracy in all three windows, but no difference
reaches the $5\%$ level after Holm correction as shown in Table~\ref{tab:placement-a800}.
\begin{table}[htbp]
\centering
\caption{\textbf{Paired comparisons across Core placements in
Figure~\ref{fig:k4-schedule}b.} Layer calls count decoder layer evaluations
per step. $\Delta$ is the selected mean minus the comparator mean
in percentage points. Intervals are pointwise. We apply Holm
correction \citep{holm1979simple} to the two-sided exact permutation
tests across the three windows.}
\label{tab:placement-a800}
\footnotesize
\setlength{\tabcolsep}{3.65pt}
\begin{tabular}{@{}ccccccccc@{}}
\toprule
Core window & EARS choice & Layer calls & Avg. (\%) & Comparator & Layer calls & Avg. (\%) & $\Delta$ [95\% CI] & Holm $p$ \\
\midrule
$[10,13]$ & \texttt{W4[3,4]} & 35 & 63.65 & \texttt{W4[4,4]} & 36 & 63.04 & $+0.61\,[-0.59,1.85]$ & 0.655 \\
$[11,14]$ & \texttt{W4[4,4]} & 36 & 65.64 & \texttt{W4[2,4]} & 34 & 64.15 & $+1.49\,[+0.26,2.74]$ & 0.058 \\
$[12,15]$ & \texttt{W4[1,4]} & 33 & 64.15 & \texttt{W4[4,4]} & 36 & 63.70 & $+0.45\,[-0.85,1.75]$ & 0.655 \\
\bottomrule
\end{tabular}
\end{table}

\subsection{Extending Core Width}
\label{app:window-sweep}

\begin{table}[htbp]
\centering
\caption{\textbf{Top five schedules for each Core
width and two uniform controls.}
The upper and lower blocks correspond to
Core windows $[12,17]$ and $[10,17]$,
respectively.
Sel.\ and Held.\ denote EARS scores scaled
by $10^3$.
Shaded rows indicate the EARS-selected
schedules, and bold marks the highest mean
accuracy within each window.}
\label{tab:width-top5}
\footnotesize
\setlength{\tabcolsep}{4.5pt}
\renewcommand{\arraystretch}{1.10}
\begin{tabular}{@{}cccccccccc@{}}
\toprule
Rank & Schedule & Layer calls & Sel. & Held.
& HotpotQA & EvalPlus & BBH & GSM8K & Avg. \\
\midrule
\rowcolor{taperblue}
1 & \texttt{W6[6,2]} & 36 & 3.275 & 2.550
& 40.43 & 56.27 & 72.04 & \textbf{90.62} & \textbf{64.84} \\
2 & \texttt{W6[5,2]} & 35 & 2.992 & 2.445
& 41.41 & \textbf{56.46} & 72.41 & 89.06 & 64.83 \\
3 & \texttt{W6[4,2]} & 34 & 2.980 & 2.205
& 40.82 & 55.35 & 70.37 & 88.09 & 63.66 \\
4 & \texttt{W6[6,3]} & 37 & 2.640 & 1.677
& 37.89 & 54.24 & 70.56 & 88.67 & 62.84 \\
5 & \texttt{W6[2,2]} & 32 & 2.624 & 1.742
& 39.65 & 54.24 & \textbf{74.07} & 88.87 & 64.21 \\
22 & \texttt{W6[4,4]} & 36 & 1.846 & 1.326
& \textbf{42.38} & 54.06 & 71.11 & 88.67 & 64.06 \\
33 & \texttt{W6[6,6]} & 40 & 1.351 & 1.277
& 38.87 & 54.24 & 71.48 & 89.06 & 63.41 \\
\midrule
\rowcolor{taperblue}
1 & \texttt{W8[8,2]} & 38 & 3.744 & 2.777
& \textbf{41.60} & \textbf{56.46} & 70.74 & 89.26 & 64.51 \\
2 & \texttt{W8[7,2]} & 37 & 3.556 & 2.721
& 40.04 & 55.35 & 70.37 & 89.06 & 63.71 \\
3 & \texttt{W8[6,2]} & 36 & 3.275 & 2.550
& 40.43 & 56.27 & 72.04 & \textbf{90.62} & \textbf{64.84} \\
4 & \texttt{W8[5,2]} & 35 & 2.992 & 2.445
& 41.41 & \textbf{56.46} & \textbf{72.41} & 89.06 & 64.83 \\
5 & \texttt{W8[8,3]} & 39 & 2.984 & 2.046
& 39.45 & 55.72 & 69.26 & 90.43 & 63.72 \\
\bottomrule
\end{tabular}
\end{table}

We extend the Core width from four to six
and eight layers while keeping $K=3$ fixed.
We consider seven consecutive six-layer windows
from $[9,14]$ to $[15,20]$ and five consecutive
eight-layer windows from $[9,16]$ to $[13,20]$,
with 36 and 64 candidate schedules per window,
respectively.
For each width, we select the window containing
the highest-scoring schedule on the selection
split and evaluate its five highest-ranked
schedules on the downstream tasks.
As shown in Table~\ref{tab:width-top5},
EARS selects \texttt{W6[6,2]} at $[12,17]$
and \texttt{W8[8,2]} at $[10,17]$, achieving
mean accuracies of $64.84\%$ and $64.51\%$,
respectively.
Among the five evaluated candidates, the
selected schedule ranks first for $W=6$ and
third for $W=8$.
At the same budget of 36 layer calls per step,
\texttt{W6[6,2]} outperforms uniform recurrence
\texttt{W6[4,4]} by $0.78$~pp $[-0.69,2.30]$.
It also outperforms full repetition
\texttt{W6[6,6]} by $1.43$~pp $[0.004,2.812]$
while requiring four fewer layer calls per step.

\FloatBarrier
\section{Component Ablations}
\label{app:ablations}

All experiments use Core window $[12,15]$, $K=3$, P1 unless noted, and 33 layer
calls per decoding step on A800 GPUs. We report accuracy differences in
percentage points and pointwise 95\% paired bootstrap intervals following Appendix~\ref{app:protocol}.

\subsection{Re-entry Ablation}
\label{app:reentry}

\paragraph{Accuracy and decoding cost.}

\begin{table}[!htbp]
\centering
\caption{\textbf{Re-entry ablation under \texttt{W4[1,4]}.}
We average accuracy (\%) across the four tasks and output length across questions.
Table~\ref{tab:coda-ablation} weights tasks equally for length.
The lower panel reports anchored minus each alternative.
Bold intervals exclude zero.}
\label{tab:w414-reentry-gen4}
\footnotesize
\setlength{\tabcolsep}{4pt}
\begin{tabular}{@{}llcccccc@{}}
\toprule
Model & Re-entry & HotpotQA & EvalPlus & BBH & GSM8K & Avg. & Tokens \\
\midrule
Qwen3-0.6B & Direct & 29.88 & 32.66 & 50.56 & \textbf{77.15} & 47.56 & 1175.6 \\
 & Rolling & 31.64 & \textbf{38.56} & 52.78 & 74.80 & 49.45 & 826.5 \\
\rowcolor{taperblue} & Anchored & \textbf{32.23} & 36.72 & \textbf{56.11} & 75.98 & \textbf{50.26} & 804.9 \\
\midrule
Qwen3-1.7B & Direct & 38.48 & 50.74 & 69.44 & 87.30 & 61.49 & 1671.1 \\
 & Rolling & 39.84 & \textbf{54.98} & \textbf{72.04} & \textbf{89.06} & 63.98 & 1119.0 \\
\rowcolor{taperblue} & Anchored & \textbf{42.77} & 53.69 & 71.67 & 88.48 & \textbf{64.15} & 1041.7 \\
\bottomrule
\end{tabular}

\smallskip
\setlength{\tabcolsep}{3pt}
\begin{tabular}{@{}lcccc@{}}
\toprule
& \multicolumn{2}{c}{Qwen3-0.6B} & \multicolumn{2}{c}{Qwen3-1.7B} \\
\cmidrule(lr){2-3}\cmidrule(l){4-5}
Change & vs.\ Direct & vs.\ Rolling & vs.\ Direct & vs.\ Rolling \\
\midrule
HotpotQA & $+2.34\,[-1.56,6.25]$ & $+0.59\,[-2.73,3.91]$ & $\boldsymbol{+4.30\,[0.98,7.62]}$ & $+2.93\,[0.00,5.86]$ \\
EvalPlus & $\boldsymbol{+4.06\,[1.48,6.83]}$ & $\boldsymbol{-1.85\,[-3.32,-0.37]}$ & $+2.95\,[-0.55,6.46]$ & $-1.29\,[-3.14,0.55]$ \\
BBH & $\boldsymbol{+5.56\,[1.48,9.81]}$ & $+3.33\,[-0.56,7.41]$ & $+2.22\,[-1.11,5.56]$ & $-0.37\,[-3.52,2.96]$ \\
GSM8K & $-1.17\,[-4.30,2.15]$ & $+1.17\,[-2.15,4.49]$ & $+1.17\,[-0.78,3.32]$ & $-0.59\,[-2.93,1.56]$ \\
Avg. & $\boldsymbol{+2.70\,[0.96,4.50]}$ & $+0.81\,[-0.75,2.42]$ & $\boldsymbol{+2.66\,[1.12,4.19]}$ & $+0.17\,[-1.13,1.47]$ \\
Calls (\%) & $\boldsymbol{-31.53\,[-35.50,-27.41]}$ & $-2.61\,[-8.18,3.28]$ & $\boldsymbol{-37.66\,[-40.09,-35.19]}$ & $\boldsymbol{-6.91\,[-11.59,-2.53]}$ \\
\bottomrule
\end{tabular}
\end{table}

\begin{table}[!hbtp]
\centering
\caption{\textbf{Relative deviations under identical inputs.}
Prompt measures the first decoding position for each of 2,106 questions in the four tasks.
Forced covers up to 32 teacher-forced solution tokens per GSM8K example,
yielding 16,377 positions across 512 examples.
We average over positions within each example and then over examples.
Bold denotes the smallest deviations.}
\label{tab:w414-reentry-drift}
\footnotesize
\setlength{\tabcolsep}{5pt}
\begin{tabular}{@{}lllccccc@{}}
\toprule
Model & Probe & Re-entry & $\mathrm{In}_2$ & $\mathrm{In}_3$ & $\mathrm{Out}_2$ & $\mathrm{Out}_3$ & Logit $\ell_2$ \\
\midrule
Qwen3-0.6B & Prompt & Direct & 0.3685 & 1.0489 & 0.3384 & 0.6363 & 0.0890 \\
 &  & Rolling & 0.3192 & 0.3425 & 0.2767 & 0.2286 & 0.0357 \\
\rowcolor{taperblue}  &  & Anchored & \textbf{0.1228} & \textbf{0.2696} & \textbf{0.1181} & \textbf{0.1865} & \textbf{0.0287} \\
 & Forced & Direct & 0.3922 & 1.1207 & 0.3642 & 0.6870 & 0.2072 \\
 &  & Rolling & 0.3510 & 0.3624 & 0.3164 & 0.2528 & 0.0791 \\
\rowcolor{taperblue}  &  & Anchored & \textbf{0.1308} & \textbf{0.2916} & \textbf{0.1290} & \textbf{0.2086} & \textbf{0.0666} \\
\midrule
Qwen3-1.7B & Prompt & Direct & 0.5446 & 1.7069 & 0.4676 & 0.9814 & 0.1409 \\
 &  & Rolling & 0.4031 & 0.5294 & 0.3333 & 0.3637 & 0.0611 \\
\rowcolor{taperblue}  &  & Anchored & \textbf{0.1815} & \textbf{0.4299} & \textbf{0.1712} & \textbf{0.3028} & \textbf{0.0569} \\
 & Forced & Direct & 0.5008 & 1.7122 & 0.4413 & 0.9444 & 0.3103 \\
 &  & Rolling & 0.4062 & 0.5352 & 0.3561 & 0.3555 & 0.1437 \\
\rowcolor{taperblue}  &  & Anchored & \textbf{0.1669} & \textbf{0.4400} & \textbf{0.1599} & \textbf{0.2990} & \textbf{0.1246} \\
\bottomrule
\end{tabular}
\end{table}

We compare three re-entry variants on the four tasks
described in Appendix~\ref{app:protocol}, fixing
the \texttt{W4[1,4]} schedule, Coda input,
and initial-pass KV reuse.
As shown in Table~\ref{tab:w414-reentry-gen4},
anchored re-entry improves mean accuracy over
direct re-entry by $+2.70$~pp on Qwen3-0.6B and
$+2.66$~pp on Qwen3-1.7B.
Compared with rolling re-entry, it achieves higher mean accuracy on both models,
although both confidence intervals include zero.
It also reduces decoding layer calls by $6.91\%$
on Qwen3-1.7B relative to rolling re-entry, making it a practical default overall.

\paragraph{Hidden-state drift.}
We measure hidden-state deviations at the
first decoding position of all 2,106 prompts in the four tasks described in Appendix~\ref{app:protocol}
and at up to 32 solution token positions
per example on 512 GSM8K questions.
For the latter, we use teacher forcing to
ensure identical token histories across
re-entry variants.
For each recurrent iteration $r\in\{2,3\}$,
we compute the relative $\ell_2$ deviations
of the re-entry input and recurrent output in FP32,
\[
\mathrm{In}_r =
\frac{\|h_{\ell_r}^{(r)}-h_{\ell_r}^{(1)}\|_2}
     {\|h_{\ell_r}^{(1)}\|_2},
\qquad
\mathrm{Out}_r =
\frac{\|y_r-y_1\|_2}{\|y_1\|_2},
\qquad
\ell_2=15,\quad \ell_3=12.
\]
$\mathrm{In}_r$ measures the deviation from
the initial-pass input at the same layer,
while $\mathrm{Out}_r$ measures the deviation
from the initial Core output.
As shown in Table~\ref{tab:w414-reentry-drift},
anchored re-entry consistently yields the
smallest mean deviations of both the re-entry input
and recurrent output across both models and settings.
Compared with rolling re-entry, it reduces
$\mathrm{In}_3$ at the first decoding position by
$21.27\%$ on Qwen3-0.6B and $18.79\%$ on
Qwen3-1.7B, with corresponding reductions in
$\mathrm{Out}_3$ of $18.42\%$ and $16.75\%$.
We further examine deviations in output logits
relative to the frozen backbone.
Anchored re-entry also yields the smallest
relative $\ell_2$ deviations in output logits
across both models.
On Qwen3-1.7B EvalPlus, the mean first-position
predictive KL divergence from the frozen backbone
increases from $0.0196$ to $0.0648$
relative to rolling re-entry.
This suggests that anchoring can constrain
hidden-state drift while still allowing changes
in the predictive distribution.
\FloatBarrier

\begingroup
\setlength{\intextsep}{5pt}
\captionsetup{skip=4pt}
\subsection{Coda Input Ablation}
\label{app:coda-weight}

\begin{table}[!htbp]
\centering
\caption{\textbf{Coda input ablation on Qwen3-1.7B from Table~\ref{tab:coda-ablation}.} We report accuracy in percent with pointwise 95\% confidence intervals. The four-task average assigns equal weight to each benchmark using unrounded scores. The last row reports the paired accuracy gain of equal averaging over each alternative in percentage points. Bold denotes the highest accuracy in each row.}
\label{tab:coda-input-intervals}
\footnotesize
\setlength{\tabcolsep}{0pt}
\begin{tabular}{@{}p{0.112\linewidth}*{4}{>{\centering\arraybackslash}p{0.222\linewidth}}@{}}
\toprule
Task & $d_3$ & $(y_1+d_3)/2$ & $y_3$ & $\boldsymbol{(y_1+y_3)/2}$ \\
\midrule
HotpotQA & $27.54\,[23.82,31.45]$ & $33.79\,[29.69,37.89]$ & $41.80\,[37.50,46.09]$ & $\textbf{42.77}\,[38.48,47.07]$ \\
EvalPlus & $\textbf{57.93}\,[53.87,62.18]$ & $56.09\,[52.03,60.33]$ & $53.32\,[49.08,57.56]$ & $53.69\,[49.45,57.93]$ \\
BBH & $67.96\,[64.07,71.85]$ & $70.56\,[66.67,74.26]$ & $71.48\,[67.59,75.19]$ & $\textbf{71.67}\,[67.96,75.37]$ \\
GSM8K & $88.67\,[85.94,91.41]$ & $\textbf{89.06}\,[86.33,91.60]$ & $88.48\,[85.55,91.21]$ & $88.48\,[85.55,91.21]$ \\
\midrule
\rowcolor{taperblue} \textbf{Avg.} & $60.53\,[58.68,62.42]$ & $62.37\,[60.50,64.25]$ & $63.77\,[61.90,65.73]$ & $\textbf{64.15}\,[62.23,66.04]$ \\
\midrule
$\Delta$ Avg.~(pp) & $+3.62\,[1.98,5.23]$ & $+1.78\,[0.30,3.25]$ & $+0.38\,[-1.07,1.80]$ & Ref. \\
\bottomrule
\end{tabular}
\end{table}
\FloatBarrier

\subsection{KV Cache Policies}
\label{app:history}

\begin{table}[!htbp]
\centering
\caption{\textbf{KV-cache policies from Table~\ref{tab:kv-ablation}.}
We report Qwen3-1.7B accuracy in percent with pointwise 95\% confidence intervals. All policies recompute the current token's keys and values at each iteration and differ in which states are retained for subsequent tokens. The last row gives the paired change in four-task mean accuracy relative to \texttt{KV1-first} in percentage points.}
\label{tab:kv-policy-intervals}
\footnotesize
\setlength{\tabcolsep}{0pt}
\begin{tabular}{@{}p{0.112\linewidth}*{4}{>{\centering\arraybackslash}p{0.222\linewidth}}@{}}
\toprule
Task & \texttt{KV1-last} & \texttt{KV[1,2,2]} & \texttt{KV[1,2,3]} & \textbf{\texttt{KV1-first}} \\
\midrule
HotpotQA & $\textbf{45.31}\,[41.02,49.61]$ & $40.82\,[36.52,45.12]$ & $44.14\,[39.84,48.44]$ & $42.77\,[38.48,47.07]$ \\
EvalPlus & $52.21\,[47.97,56.46]$ & $53.32\,[49.26,57.38]$ & $\textbf{53.87}\,[49.63,58.12]$ & $53.69\,[49.45,57.93]$ \\
BBH & $70.00\,[65.93,73.89]$ & $\textbf{72.59}\,[68.70,76.30]$ & $70.93\,[67.04,74.63]$ & $71.67\,[67.96,75.37]$ \\
GSM8K & $88.87\,[86.13,91.60]$ & $\textbf{89.45}\,[86.72,91.99]$ & $87.89\,[84.96,90.63]$ & $88.48\,[85.55,91.21]$ \\
\midrule
\rowcolor{taperblue} \textbf{Avg.} & $64.10\,[62.16,66.01]$ & $64.05\,[62.14,65.94]$ & $\textbf{64.21}\,[62.27,66.11]$ & $64.15\,[62.23,66.04]$ \\
\midrule
$\Delta$ Avg.~(pp) & $-0.05\,[-1.57,1.47]$ & $-0.10\,[-1.47,1.25]$ & $+0.06\,[-1.27,1.37]$ & Ref. \\
\bottomrule
\end{tabular}
\end{table}
\FloatBarrier

\subsection{Prefill Policies}
\label{app:prefill-policies}

\begin{table}[!htbp]
\centering
\caption{\textbf{Standard and recurrent prefill from Table~\ref{tab:prefill-ablation}.}
We report accuracy in percent and paired changes from standard to recurrent prefill. Pointwise 95\% confidence intervals use paired resampling of batches for time to first token and questions for accuracy and TFLOPs per question. Bold denotes the higher accuracy in each row.}
\footnotesize
\label{tab:prefill-policy-intervals}
\setlength{\tabcolsep}{0pt}
\begin{tabular}{@{}p{0.085\linewidth}*{2}{>{\centering\arraybackslash}p{0.169\linewidth}}>{\centering\arraybackslash}p{0.184\linewidth}>{\centering\arraybackslash}p{0.188\linewidth}>{\centering\arraybackslash}p{0.205\linewidth}@{}}
\toprule
Task & Standard prefill & Recurrent prefill & $\Delta$ Acc. (pp) & $\Delta$ TTFT (ms) & $\Delta$ TFLOPs \\
\midrule
HotpotQA & $\textbf{42.77}\,[38.48,47.07]$ & $39.65\,[35.35,43.95]$ & $-3.13\,[-6.05,-0.20]$ & $+182.3\,[153.5,214.6]$ & $+0.568\,[0.349,0.786]$ \\
EvalPlus & $53.69\,[49.45,57.93]$ & $\textbf{56.09}\,[51.85,60.33]$ & $+2.40\,[0.18,4.61]$ & $+25.7\,[18.0,35.2]$ & $+0.105\,[0.082,0.129]$ \\
BBH & $71.67\,[67.96,75.37]$ & $\textbf{72.41}\,[68.52,76.11]$ & $+0.74\,[-2.59,4.07]$ & $+10.4\,[8.8,12.1]$ & $+1.371\,[0.108,3.041]$ \\
GSM8K & $\textbf{88.48}\,[85.55,91.21]$ & $88.09\,[85.16,90.82]$ & $-0.39\,[-2.34,1.56]$ & $+7.2\,[6.3,8.1]$ & $-0.041\,[-0.627,0.507]$ \\
\midrule
\rowcolor{taperblue} \textbf{Avg.} & $\textbf{64.15}\,[62.23,66.04]$ & $64.06\,[62.12,65.95]$ & $-0.09\,[-1.39,1.22]$ & $+56.4\,[48.9,64.8]$ & $+0.501\,[0.143,0.937]$ \\
\bottomrule
\end{tabular}
\end{table}
\FloatBarrier
\endgroup
\section{Inference and Schedule Selection Costs}
\label{app:cost_voting}
\providecolor{taperblue}{RGB}{231,239,247}
\begingroup
\setlength{\parskip}{2pt}
\setlength{\floatsep}{5pt}
\setlength{\textfloatsep}{6pt}
\setlength{\intextsep}{5pt plus 1pt minus 1pt}
\setlength{\aboverulesep}{1.2pt}
\setlength{\belowrulesep}{1.2pt}
\captionsetup[table]{skip=3pt,font=footnotesize}
\renewcommand{\arraystretch}{0.94}

\subsection{Generation Cost per Question}
\label{app:generation-cost}

\small
\paragraph{FLOPs.}
We count FLOPs for linear projections and causal attention, excluding padding, on the six generation benchmarks in Table~\ref{tab:main-baselines}. Decoding starts at the final prompt token. For EGLR, we bound attention costs by placing unlogged iterations as early or late as the recorded counts allow. We omit fixed-length estimates because the generated tokens determine which positions trigger refinement.

\begin{table}[!htbp]
\centering
\caption{\textbf{Mean cost per question over 4,465 examples.}
Both changes are relative to Frozen Base. Fixed-length estimates use Frozen Base output length. Observed estimates use each method's output length. Brackets give computational bounds for EGLR.}
\label{tab:gen-flops}
\footnotesize
\setlength{\tabcolsep}{5pt}
\begin{tabular}{@{}cccccc@{}}
\toprule
Model & Method & Output tokens & TFLOPs/question & Fixed-length $\Delta$ & Observed $\Delta$ \\
\midrule
Qwen3-0.6B & Frozen Base & 1,426.76 & 3.37 & $0.00\%$ & $0.00\%$ \\
 & TFLT & 1,347.06 & 3.89 & $+24.80\%$ & $+15.72\%$ \\
 & TAPS & 1,390.11 & 4.05 & $+24.80\%$ & $+20.36\%$ \\
 & EGLR & 1,438.55 & $[3.47,3.53]$ & --- & $[+3.26,+4.99]\%$ \\
\rowcolor{taperblue}
 & \textbf{U-Loop} & 1,401.68 & 3.72 & $+13.18\%$ & $+10.58\%$ \\
\midrule
Qwen3-1.7B & Frozen Base & 1,648.12 & 8.27 & $0.00\%$ & $0.00\%$ \\
 & TFLT & 1,661.06 & 10.32 & $+25.03\%$ & $+24.87\%$ \\
 & TAPS & 1,883.43 & 11.74 & $+25.03\%$ & $+42.00\%$ \\
 & EGLR & 1,749.32 & $[9.09,9.15]$ & --- & $[+9.94,+10.75]\%$ \\
\rowcolor{taperblue}
 & \textbf{U-Loop} & 1,778.38 & 10.01 & $+12.92\%$ & $+21.14\%$ \\
\midrule
Qwen3-4B & Frozen Base & 1,242.41 & 15.55 & $0.00\%$ & $0.00\%$ \\
 & TFLT & 1,156.86 & 17.73 & $+20.84\%$ & $+14.04\%$ \\
 & TAPS & 1,072.44 & 16.46 & $+20.84\%$ & $+5.90\%$ \\
 & EGLR & 1,243.89 & $[15.76,15.84]$ & --- & $[+1.38,+1.88]\%$ \\
\rowcolor{taperblue}
 & \textbf{U-Loop} & 1,222.31 & 17.85 & $+16.20\%$ & $+14.81\%$ \\
\midrule
Llama-3.2-3B & Frozen Base & 169.27 & 3.67 & $0.00\%$ & $0.00\%$ \\
 & TFLT & 172.75 & 4.72 & $+27.53\%$ & $+28.34\%$ \\
 & TAPS & 183.80 & 4.81 & $+27.53\%$ & $+31.02\%$ \\
 & EGLR & 174.95 & $[3.76,3.76]$ & --- & $[+2.30,+2.32]\%$ \\
\rowcolor{taperblue}
 & \textbf{U-Loop} & 168.29 & 3.84 & $+4.80\%$ & $+4.46\%$ \\
\bottomrule
\end{tabular}
\end{table}

\paragraph{End-to-end timing.}
We sample 108 questions per task, including 86 bridge and 22 comparison questions from HotpotQA, four per BBH subtask, and 27 per GSM8K prompt-length quartile. Each of two A800s processes nine batches of 18, grouped by task and prompt length. We vary method order while keeping batches and GPU assignments fixed.
Timing runs from tokenized inputs through host transfer, including sampling and batch compaction without new arrivals. We exclude loading, warm-up, and grading. EGLR uses per-request prefill and batched decoding, with all additional iteration positions logged. We retain context-limited outputs.
As shown in Table~\ref{tab:real-prompts},
U-Loop and TFLT generate nearly identical numbers
of tokens per request, while U-Loop requires
$11.42\%$ fewer FLOPs.
U-Loop reduces mean request latency by $6.47\%$
and $16.90\%$ relative to TFLT and TAPS,
respectively.
EGLR achieves the highest token throughput,
while U-Loop reduces TTFT by $41.6\%$
relative to EGLR.

\begin{table}[!htbp]
\centering
\caption{\textbf{End-to-end generation efficiency of Qwen3-1.7B
on 324 questions.}
Tokens, TFLOPs, time to first token (TTFT), and request latency are averaged over individual requests.
Batch reports mean batch completion time.
Throughput is computed by dividing total generated tokens or
completed answers by cumulative batch execution time.}
\label{tab:real-prompts}
\footnotesize
\setlength{\tabcolsep}{6pt}
\renewcommand{\arraystretch}{1.08}
\begin{tabular}{@{}cccccccc@{}}
\toprule
Method & Tokens & TFLOPs & TTFT (ms) & Batch (s) & Request (s) & Tok/s/GPU & Ans/s/GPU \\
\midrule
Frozen Base & 1,267.2 & 6.870 & 441.2 & 196.86 & 37.35 & 115.9 & 0.091 \\
TFLT & 1,367.6 & 9.153 & 540.7 & 273.69 & 52.42 & 89.9 & 0.066 \\
TAPS & 1,515.5 & 9.950 & 539.9 & 296.06 & 59.00 & 92.1 & 0.061 \\
EGLR & 1,360.7 & 7.333 & 785.8 & 172.78 & 47.78 & 141.8 & 0.104 \\
\rowcolor{taperblue} \textbf{U-Loop} & 1,365.7 & 8.108 & 458.7 & 244.29 & 49.03 & 100.6 & 0.074 \\
\bottomrule
\end{tabular}
\end{table}

\subsection{Offline Schedule Selection}
\label{app:ears-cost}

\begin{table}[!htbp]
\centering
\caption{\textbf{Offline EARS search on one A800.}
The first four numeric columns report TFLOPs, with trajectory counts in parentheses. Search sums calibration and selection before rounding. GPU time excludes loading and warm-up. Spearman's $\rho$ compares schedule rankings from two runs on the same selection split.}
\label{tab:ears-cost}
\footnotesize
\setlength{\tabcolsep}{6pt}
\renewcommand{\arraystretch}{1.08}
\begin{tabular}{@{}ccccccc@{}}
\toprule
Model & Calibration (40) & Selection (158) & Search & Held-out (158) & GPU min & $\rho$ \\
\midrule
Qwen3-0.6B & 1,361.68 & 3,493.26 & 4,854.94 & 3,573.72 & 2.62 & 0.965 \\
Qwen3-1.7B & 3,654.43 & 9,046.45 & 12,700.88 & 9,243.64 & 3.28 & 0.932 \\
Qwen3-4B & 8,745.93 & 21,832.11 & 30,578.04 & 22,369.75 & 5.33 & 0.979 \\
Llama-3.2-3B & 6,769.91 & 16,297.13 & 23,067.03 & 16,788.15 & 3.72 & 0.991 \\
\bottomrule
\end{tabular}
\end{table}

At $W=4$ and $K=3$, we calibrate the frozen backbone and 16 schedules separately. Selection shares the Prelude and first Core traversal across schedules. Search takes 2.62--5.33 GPU minutes, excluding teacher generation and held-out evaluation. Appendix~\ref{app:ears-objective} describes the trajectory splits.
The top schedule changes only on Qwen3-0.6B. The original top two scores differ by $1.96\times10^{-6}$. The second run selects \texttt{W4[3,4]}. We retain the original \texttt{W4[1,4]} for downstream evaluation.

\normalsize

\subsection{Latency and Throughput}
\label{app:decode-timing}

\paragraph{Controlled decoding.}
We evaluate EGLR separately 
in Table~\ref{tab:real-prompts}, since its
entropy-dependent recurrence makes decoding
cost sensitive to token content.
On one 80\,GB A800, we decode pre-generated random token IDs with incremental KV updates and full logits, excluding sampling. We reset the cached prefix between trials and report medians of three trials after warm-up.
For Table~\ref{tab:timing}, we double the batch size from 1 to 256 until out-of-memory failure. TTFT includes prefill of the first $P-1$ tokens and processing the final prompt token through the first logits. We measure TPOT over 16 subsequent steps.

\begin{table}[!htbp]
\centering

\caption{\textbf{Controlled decoding at the largest shared batch size in the 16-step sweep.}
We measure TTFT (s), TPOT (ms), and peak allocated memory (Alloc., GiB) at this batch size. $b_{\max}$ and Peak denote each method's largest feasible batch and peak throughput (tokens/s/GPU). All methods require 112\,KiB of persistent
KV-cache storage per token on the 28-layer
models and 144\,KiB on Qwen3-4B.}
\label{tab:timing}
\scriptsize
\setlength{\tabcolsep}{3.1pt}
\begin{tabular}{@{}cc*{12}{c}@{}}
\toprule
& & \multicolumn{6}{c}{1,024 prompt tokens} & \multicolumn{6}{c}{8,192 prompt tokens} \\
\cmidrule(lr){3-8}\cmidrule(lr){9-14}
Model & Method & Batch & TTFT & TPOT & Alloc. & $b_{\max}$ & Peak & Batch & TTFT & TPOT & Alloc. & $b_{\max}$ & Peak \\
\midrule
Qwen3-0.6B & Frozen Base & 256 & 3.857 & 173.76 & 37.64 & 256 & 1473.31 & 32 & 9.573 & 170.24 & 45.33 & 32 & 187.97 \\
 & TFLT &  & 4.998 & 223.60 & 39.64 & 256 & 1144.91 &  & 12.437 & 219.03 & 47.33 & 32 & 146.10 \\
 & TAPS &  & 5.027 & 223.76 & 39.14 & 256 & 1144.10 &  & 12.450 & 219.28 & 46.83 & 32 & 145.93 \\
\rowcolor{taperblue}
 & \textbf{U-Loop} &  & 3.880 & 205.19 & 37.64 & 256 & 1247.63 &  & 9.604 & 201.13 & 45.33 & 32 & 159.10 \\
\midrule
Qwen3-1.7B & Frozen Base & 256 & 6.599 & 177.06 & 46.24 & 256 & 1445.82 & 32 & 12.748 & 171.82 & 49.42 & 32 & 186.24 \\
 & TFLT &  & 8.485 & 227.69 & 50.23 & 256 & 1124.32 &  & 16.070 & 221.09 & 53.42 & 32 & 144.73 \\
 & TAPS &  & 8.531 & 227.89 & 49.23 & 256 & 1123.33 &  & 16.116 & 221.34 & 52.42 & 32 & 144.57 \\
\rowcolor{taperblue}
 & \textbf{U-Loop} &  & 6.625 & 209.05 & 46.24 & 256 & 1224.61 &  & 12.636 & 202.97 & 49.42 & 32 & 157.66 \\
\midrule
Qwen3-4B & Frozen Base & 128 & 7.349 & 218.73 & 36.41 & 128 & 585.21 & 16 & 14.412 & 207.25 & 37.17 & 16 & 77.20 \\
 & TFLT &  & 9.025 & 267.53 & 38.90 & 128 & 478.45 &  & 17.640 & 253.55 & 39.67 & 16 & 63.10 \\
 & TAPS &  & 9.062 & 267.70 & 38.28 & 128 & 478.15 &  & 17.654 & 253.76 & 39.04 & 16 & 63.05 \\
\rowcolor{taperblue}
 & \textbf{U-Loop} &  & 7.420 & 267.64 & 36.41 & 128 & 478.25 &  & 14.404 & 253.67 & 37.17 & 16 & 63.07 \\
\midrule
Llama-3.2-3B & Frozen Base & 128 & 4.980 & 132.35 & 30.25 & 256 & 1006.83 & 16 & 9.152 & 126.35 & 31.10 & 32 & 132.61 \\
 & TFLT &  & 6.432 & 170.29 & 33.25 & 128 & 751.67 &  & 11.821 & 162.64 & 34.10 & 16 & 98.38 \\
 & TAPS &  & 6.471 & 170.55 & 32.50 & 256 & 782.34 &  & 11.852 & 162.95 & 33.35 & 16 & 98.19 \\
\rowcolor{taperblue}
 & \textbf{U-Loop} &  & 5.001 & 156.39 & 30.25 & 256 & 853.19 &  & 9.188 & 149.37 & 31.10 & 32 & 112.35 \\
\bottomrule
\end{tabular}
\end{table}

Across the four settings in Figure~\ref{fig:decode-batch},
U-Loop reduces TTFT by $21$--$23\%$ relative
to TFLT and TAPS at the shared batch size.
With \texttt{W4[1,4]} fixed on Qwen3-1.7B,
switching from recurrent to standard prefill
reduces mean TTFT by 56.4\,ms.

\paragraph{Latency--throughput trade-off.}
We use TFLT as the reference because its TPOT differs from
that of TAPS by less than $0.2\%$ at shared batch sizes in the four settings of Figure~\ref{fig:decode-batch}.
In a separate 16-step sweep, we test additional U-Loop batch
sizes near TFLT's peak throughput.
We select the smallest tested U-Loop batch size whose median
throughput matches or exceeds TFLT's peak median throughput.
U-Loop reduces TPOT by $44.03$--$57.92\%$ at matched throughput
and by $8.05$--$8.15\%$ at the same batch size as TFLT's
peak-throughput configuration.

\begin{table}[!htbp]
\centering
\caption{\textbf{Measured latency at TFLT's throughput target.}
Savings compare median TPOT at the two listed batches. The peak ratio divides U-Loop's highest measured throughput by TFLT's across all batches in this separate sweep.}
\label{tab:decode-matching}
\scriptsize
\setlength{\tabcolsep}{3.1pt}
\begin{tabular}{@{}cccccccccc@{}}
\toprule
& & \multicolumn{2}{c}{Batch size} & \multicolumn{2}{c}{Tokens/s}
& \multicolumn{2}{c}{TPOT (ms)} & TPOT & Peak \\
\cmidrule(lr){3-4}\cmidrule(lr){5-6}\cmidrule(lr){7-8}
Model & Context & TFLT & U-Loop & TFLT & U-Loop & TFLT & U-Loop & savings & ratio \\
\midrule
Qwen3-1.7B & 1K & 256 & 108 & 1,123.41 & 1,126.28 & 227.88 & 95.89 & $57.92\%$ & $1.09\times$ \\
Qwen3-1.7B & 8K & 32 & 18 & 144.57 & 145.30 & 221.34 & 123.88 & $44.03\%$ & $1.09\times$ \\
Llama-3.2-3B & 1K & 128 & 62 & 749.81 & 750.99 & 170.71 & 82.56 & $51.64\%$ & $1.13\times$ \\
Llama-3.2-3B & 8K & 16 & 9 & 98.14 & 102.12 & 163.03 & 88.13 & $45.94\%$ & $1.14\times$ \\
\bottomrule
\end{tabular}
\end{table}

\paragraph{Long-sequence decoding.}
We reserve KV space for 1,024 decoding steps and reduce batch size
from Table~\ref{tab:timing} when necessary.
For Llama-3.2-3B with a 1K-token prompt, we use a batch size of 128 because
all methods run out of memory during prefill at a batch size of $256$.
U-Loop reduces TPOT by $8.18$--$8.26\%$
relative to TFLT on the 28-layer models.

\begin{table}[!htbp]
\centering
\caption{\textbf{TPOT at a common feasible batch size.}
Calls give decoder-layer evaluations per step for TFLT and U-Loop. Savings compare median TPOT over the first 16 and all 1,024 steps of the same continuous trials using CUDA events. Positive values favor U-Loop.}
\label{tab:decode-length}
\scriptsize
\setlength{\tabcolsep}{3.1pt}
\begin{tabular}{@{}cccccccc@{}}
\toprule
& & & Calls & \multicolumn{2}{c}{1,024-step TPOT (ms)} & \multicolumn{2}{c}{TPOT savings (\%)} \\
\cmidrule(lr){5-6}\cmidrule(lr){7-8}
Model & Context & Batch & TFLT / U-Loop & TFLT & U-Loop & 16 steps & 1,024 steps \\
\midrule
Qwen3-0.6B & 1K & 201 & 36 / 33 & 255.77 & 234.75 & $8.25$ & $8.22$ \\
 & 8K & 32 & 36 / 33 & 231.55 & 212.62 & $8.16$ & $8.18$ \\
\midrule
Qwen3-1.7B & 1K & 178 & 36 / 33 & 232.19 & 213.20 & $8.15$ & $8.18$ \\
 & 8K & 32 & 36 / 33 & 233.62 & 214.32 & $8.24$ & $8.26$ \\
\midrule
Qwen3-4B & 1K & 128 & 44 / 44 & 377.43 & 377.93 & $-0.19$ & $-0.13$ \\
 & 8K & 16 & 44 / 44 & 267.80 & 267.47 & $0.11$ & $0.12$ \\
\midrule
Llama-3.2-3B & 1K & 128 & 36 / 33 & 242.29 & 222.35 & $8.21$ & $8.23$ \\
 & 8K & 16 & 36 / 33 & 171.38 & 157.30 & $8.17$ & $8.21$ \\
\bottomrule
\end{tabular}
\end{table}

\FloatBarrier
\endgroup

\end{document}